\documentclass[letterpaper]{article} 
\usepackage{aaai2027}  
\usepackage[hyphens]{url}  
\usepackage{graphicx} 
\usepackage{natbib}  
\usepackage{caption} 
\usepackage{algorithm}
\usepackage{algpseudocode}
\usepackage{booktabs}
\usepackage{tabularx}
\usepackage{amsmath, amsthm, amssymb}
\usepackage{enumitem}
\usepackage[capitalize]{cleveref}
 
\newtheorem{proposition}{Proposition}
\newtheorem{theorem}{Theorem}
\newtheorem{corollary}{Corollary}
\newtheorem{lemma}{Lemma}

\newtheorem{remark}{Remark}
 
\newcommand{\E}{\mathbb{E}}
\newcommand{\Prob}{\mathbb{P}}
\newcommand{\Var}{\mathrm{Var}}
\newcommand{\Cov}{\mathrm{Cov}}
\newcommand{\ind}[1]{\mathbb{1}\{#1\}}
\newcommand{\Lhat}{\hat{L}}
\newcommand{\MSE}{\mathrm{MSE}}
\newcommand{\cA}{\mathcal{A}}
\newcommand{\cH}{\mathcal{H}}
\newcommand{\sgn}{\mathrm{sgn}}
\newcommand{\Amaj}{\cA_{\mathrm{maj}}}
\newcommand{\Amem}{\cA_{\mathrm{mem}}}
\newcommand{\Fr}{F_{\mathrm{rand}}}
\newcommand{\Phic}{\Phi_{\mathrm{cont}}}

\title{Memorization Justifies Spatial Cross-Validation: \\A Minimax Theory of Fold Geometry Under Dependence}
\author{
    Robin Young
}
\affiliations{
    University of Cambridge\\
    ray25@cam.ac.uk
}

\begin{document}

\maketitle

\begin{abstract}
Spatial data are usually cross-validated with spatially blocked folds, because random splits leak information between correlated neighbors. We show that whether blocking is right depends on the learning algorithm, not on the dependence alone. Our analysis uses a solvable model of $n$ sites in correlated blocks of size $r$. For a learner that cannot memorize, such as the majority algorithm, random folds estimate risk more accurately than blocked folds in the worst case. For a learner that interpolates its training data, the ranking reverses. Random-fold cross-validation then stays optimistic by a constant that does not vanish with $n$, which makes blocked folds the safer default. More generally, no validation scheme can reliably estimate the risk of every interpolating learner, but for every algorithm the error of blocked cross-validation is governed by the stability of its predictions on unseen data, with no assumption on the complexity of its hypothesis class.
\end{abstract}


\section{Introduction}
\label{sec:intro}
 
Because nearby observations are correlated \citep{tobler1970}, random train--test splits leak information, so cross-validation (CV) on spatially dependent data should hold out spatially contiguous blocks separated by at least the correlation range. This recommendation is now the default across remote sensing, ecology, and the geosciences \citep{roberts2017,ploton2020,meyer2021}, is implemented in dedicated software, and is supported by a consistent body of simulation evidence showing that random holdout overstates accuracy on autocorrelated imagery. On the other hand, \citet{wadoux2021} argue that spatial cross-validation can be systematically pessimistic, conflating within-distribution risk estimation with extrapolation to new regions. The debate persists, perhaps, because we do not have a theory of what $k$-fold cross-validation estimates under dependence, at what accuracy, and for which algorithms. 

Two recent lines of work come close to this question but do not answer it. \citet{nachum2026} give a sharp finite-sample theory of $k$-fold cross-validation as a risk estimator, but assume i.i.d.\ samples throughout. They close by asking which structures of the algorithm and the distribution change the minimax rates. A parallel literature studies learning under spatial dependence. For $n$ observations whose correlation extends over a range $r$ in $d$ dimensions, it shows the effective sample size is of order $n/r^{d}$, using the independent-block technique \citep{yu1994}, mixing-based Rademacher and stability bounds \citep{mohri_rademacher_2008,kuznetsov_generalization_2017}, dependency graphs \citep{zhang_generalization_2024}, and matching upper and lower bounds for spatially correlated images \citep{young2026}. This work concerns the sample complexity of learning, not the accuracy of cross-validation. \citet{young2026} also shows that random holdout understates the width of confidence intervals by a factor that grows with the correlation range, and argues for blocked holdout on that basis. We refine this. The wider intervals are needed for every algorithm, but which fold geometry (the way observations are assigned to folds) gives the more accurate $k$-fold estimate depends on whether the algorithm memorizes. To our knowledge, no prior work gives a minimax analysis of cross-validation as a risk estimator under dependence, as a function of fold geometry, fold count, and range. We find that dependence changes not only the rates but also the ranking of estimators, and that the ranking depends on the algorithm.
 
We work on the simplest field with dependence, which we call the \emph{block field}. It has $n$ sites split into $N=n/r$ blocks of $r$ consecutive sites, each block having one label $B_j\sim\mathrm{Ber}(p)$ shared by all of its sites. We compare two fold geometries, namely \emph{blocked} folds, contiguous and aligned with the blocks, and \emph{random} folds, which assign sites uniformly. We also compare two empirical risk minimizers (ERMs), the \emph{majority} algorithm of \citet{nachum2026}, which cannot memorize, and a \emph{block interpolator}, which memorizes every block seen in training.
 
\begin{table*}[t]
\centering
\small
\renewcommand{\arraystretch}{1.15}
\begin{tabularx}{\textwidth}{@{}l l >{\raggedright\arraybackslash}X@{}}
\toprule
Work & Dependence & What is analyzed\\
\midrule
Nachum et al.\ \citeyearpar{nachum2026,nachum2026b} & none (i.i.d.) & minimax MSE of $k$-fold CV as a risk estimator\\
$h$-/$hv$-block CV: Burman et al.\ \citeyearpar{burman1994}; Racine \citeyearpar{racine2000} & time series & consistency of model selection with gapped folds\\
Rabinowicz \& Rosset \citeyearpar{rabinowicz2022} & correlated, linear model & bias of CV and a bias-corrected estimator\\
Spatial CV: Roberts et al.\ \citeyearpar{roberts2017}; Wadoux et al.\ \citeyearpar{wadoux2021} & spatial, simulated & accuracy of random versus blocked folds\\
Record- vs.\ subject-wise CV: Saeb et al.\ \citeyearpar{saeb2017} & repeated measures & leakage of subject identity under record-wise folds\\
Mixing bounds: Yu \citeyearpar{yu1994}; Kuznetsov \& Mohri \citeyearpar{kuznetsov_generalization_2017} & mixing processes & sample complexity of learning\\
Young \citeyearpar{young2026} & spatial images & effective sample size and holdout confidence intervals\\
\midrule
\textbf{This paper} & block field & minimax MSE by fold geometry and algorithm\\
\bottomrule
\end{tabularx}
\caption{Prior analyses of cross-validation and learning under dependence.}
\label{tab:prior}
\end{table*}

\paragraph{Contributions.} We develop a theory of $k$-fold cross-validation on the block field.

\textbf{Blocked folds are the i.i.d.\ problem at sample size $n/r$} (\cref{thm:reduction}). Random folds are harder to analyze, because blocks straddle folds. For the majority algorithm we compute their bias and mean-squared error (\cref{thm:bias,thm:mse}). Random folds underestimate the risk, but when labels are balanced ($p=\tfrac12$) this costs nothing in mean-squared error (\cref{cor:identity}).

\textbf{For a learner that cannot memorize, random folds are more accurate.} Random folds behave like the plug-in estimator, which reads the risk off the overall label frequency (\cref{thm:randcollapse}). For majority, and for any ERM on fields where every site has the same feature value, they beat blocked folds in the worst case by a factor of roughly $2$ to $2.5$ for large blocks (\cref{thm:reversal}). The same computation refines the i.i.d.\ theory of \citet{nachum2026}. The worst case is a slightly unbalanced $p$ rather than $p=\tfrac12$, and the best number of folds is $k=4$ rather than $k=2$ (\cref{cor:nachumrefine}).

\textbf{For a learner that memorizes, the ranking reverses.} Random-fold cross-validation of the block interpolator stays optimistic by a constant that does not shrink with $n$ (\cref{thm:dichotomy}). Over these two learners, blocked folds are the safe choice. They cost at most a small constant factor when unnecessary, against a factor of order $n/r$ when needed (\cref{cor:safedefault}).

\textbf{For general learners, it depends on how they predict on unseen data.} Even for majority, no estimator of the risk beats the rate $r/n$ (\cref{lem:floor}), and no scheme can validate an arbitrary interpolator (\cref{prop:impossible}). For every algorithm, blocked cross-validation is accurate when its predictions on unseen features are stable as the training set changes, a property we call extrapolation stability (\cref{thm:J}).
  
\subsection{Related work}
\label{sec:related}
 
Prior work on the finite-sample accuracy of cross-validation for risk estimation, as opposed to model selection, includes the stability-based analyses of \citet{kearns1997}, \citet{anthony1998}, and \citet{bousquet2002}, and a recent asymptotic strand giving central limit theorems and confidence intervals for the CV error \citep{bayle2020,bates2024}. Most related is \citet{nachum2026, nachum2026b}, the first sharp minimax theory of the mean-squared error (MSE) of $k$-fold CV. We adopt their methodology, their criterion, and their majority algorithm, and answer their closing question in the negative direction. Dependence not only changes the rate but can also reverse the ranking of fold geometries, depending on the algorithm. An i.i.d.\ analysis cannot show this effect. By \cref{thm:reduction}, their results apply to blocked folds at sample size $n/r$, and our minimax analysis moves the worst case off $p=\tfrac12$ and the optimal fold count to $k=4$. \cref{tab:prior} summarizes what prior analyses cover.

The statistics and econometrics literatures have long modified CV for dependence, almost always by inserting gaps. $h$-block CV \citep{burman1994} and its consistent refinement $hv$-block CV \citep{racine2000} remove a buffer around each test point, and the resulting analyses concern model-selection consistency \citep{shao1993} rather than the mean-squared error of risk estimation. Closest to us in aim is \citet{rabinowicz2022}, who characterize when standard CV is unbiased under correlation and propose a bias-corrected estimator $CV_c$. Their setting is linear models with squared loss, and their focus is the bias. Our results are for classification, concern the full minimax MSE (in which, we show, the bias often costs nothing), and compare fold \emph{geometries} rather than correcting a fixed one. Their earlier work on prediction error at interpolation versus extrapolation points \citep{rabinowicz2020} is a statistical antecedent of the distinction that reappears in our \cref{sec:general}. In learning theory, generalization bounds under mixing \citep{yu1994} underpin analyses of the effective sample size of spatial data. These analyses motivate both our dependence model and the prescription of blocked holdout, but they address the sample complexity of learning, not the accuracy of cross-validation.

The recommendation to use spatially blocked folds is codified in ecology and remote sensing \citep{roberts2017,ploton2020,meyer2021} and contested by \citet{wadoux2021}, who argue it conflates within-distribution estimation with extrapolation. A similar debate plays out in clinical machine learning under the names record-wise vs subject-wise cross-validation \citep{saeb2017}. In a rebuttal, \citet{little2017} observe informally that record-wise splits are valid when the split is independent of the data, and that the failure comes from leakage of feature identity rather than from correlation itself. Our contribution is a solvable model in which the crossover, its constants, and the governing regularity condition can all be computed.

\section{Setup}
\label{sec:setting}
 
\paragraph{Block field.} Let $r,k,n$ be positive integers with $r\mid n$, $k\mid n$, and set $N:=n/r$ (number of blocks) and $m:=n/k$ (fold size). Sites $s\in\{1,\dots,n\}$ are partitioned into $N$ contiguous blocks of size $r$. A block $j$ carries a label $B_j$, and every site in block $j$ has label $y_s=B_j$. The block labels are i.i.d.\ $\mathrm{Ber}(p)$. Until \cref{sec:dichotomy} features play no role and an algorithm receives only the labeled sample $S_n=(y_1,\dots,y_n)$. From \cref{sec:dichotomy} on, each block additionally carries a feature $U_j$ drawn i.i.d.\ from an atomless distribution $\nu$, shared by its sites. A fresh draw from the field is a site of a new, independent block. The population risk of a hypothesis $h$ is $L(h):=\E_{(U,B)}[\ind{h(U)\neq B}]$, and for hypotheses that ignore features, $L(h_0)=p$ and $L(h_1)=1-p$ for the constant predictors $h_0,h_1$.
 
\paragraph{Algorithms.} The \emph{majority} algorithm $\Amaj$ \citep{nachum2026} outputs $h_1$ if the training labels sum to more than half the training size and $h_0$ otherwise. It is an ERM over the class $\{h_0,h_1\}$. The \emph{block interpolator} $\Amem$ (used from \cref{sec:dichotomy}) outputs the hypothesis that agrees with the training labels on every seen feature and predicts the training majority on unseen features. It is an ERM over the class of all measurable classifiers. Throughout, ERMs are permutation-invariant as in \citet{nachum2026}.
 
\paragraph{Fold geometries.} Given $k\mid n$, a fold assignment is a partition of the sites into folds $I_1,\dots,I_k$ of size $m$. \emph{Blocked (spatial) folds} take $I_i$ to be $m$ contiguous sites. We assume alignment, $r\mid m$, so each fold is a union of $m/r$ whole blocks. \emph{Random folds} draw the partition uniformly at random, independently of the field. For a fold assignment, write $X_i:=\sum_{s\in I_i}y_s$ for the number of one-labels in fold $i$, $Y_{-i}:=\sum_{s\notin I_i}y_s$ for the number in its training set, and $\theta:=(n-m)/2$ for the majority threshold of a training set of size $n-m$.

\paragraph{Estimator and criterion.} The $k$-fold cross-validation estimator is $\Lhat_{\mathrm{CV}}=\frac1k\sum_{i=1}^k\Lhat_i$, where $\Lhat_i$ is the average $0$--$1$ loss of $\cA(S_{-i})$ on fold $i$. The accuracy criterion is the mean-squared error against the risk of the full-sample hypothesis, $\MSE:=\E\big[(\Lhat_{\mathrm{CV}}-L(\cA(S_n)))^2\big]$, and minimax quantities take suprema over a family of fields (here over $p$, and in \cref{sec:general} over richer families). For $\Amaj$ we have $L(\Amaj(S_n))=p+(1-2p)H$ with $H:=\ind{\sum_s y_s>n/2}$. At $p=\tfrac12$ the target is $\tfrac12$ a.s. and the MSE is the second moment of $\Lhat_{\mathrm{CV}}-\tfrac12$.
 
\paragraph{Normalizations.} We state limits for $n\to\infty$ with $r,k$ fixed (all our identities are finite-$n$). Two standardizations recur. The field fluctuation $Z$ is the standardized version of $\hat p-p$, where $\hat p:=\frac1n\sum_s y_s$. The fold fluctuations $V_1,\dots,V_k$ are standardized versions of $X_i-m\hat p$. They satisfy $\sum_iV_i=0$ and are exchangeable with pairwise correlation $-1/(k-1)$. We write $\lambda:=1-1/k$, $t:=k-1$, and $\varphi,\Phi$ for the standard normal density and distribution function.

\section{On the block field at $p=\tfrac12$}
\label{sec:exact}

We begin at $p=\tfrac12$, where the target risk is $\tfrac12$ whatever the algorithm learns, so all error comes from the fold estimates. Blocked folds reduce to the i.i.d.\ theory. Random folds are the new case, because blocks straddle folds and couple the fold estimates.

\subsection{Blocked folds reduce to the i.i.d.\ theory}
 
\begin{theorem}[Reduction]
\label{thm:reduction}
Under aligned blocked folds with $r\mid m$, the joint law of $(\Lhat_1,\dots,\Lhat_k,\,L(\Amaj(S_n)))$ on the block field with parameters $(n,r,k,p)$ coincides with its law in the i.i.d.\ setting of \citet{nachum2026} with parameters $(N,k,p)$, $N=n/r$. In particular, at $p=\tfrac12$,
\[
\MSE^{(k)}_{\mathrm{blocked}}\;=\;\frac{k-1}{k}\,\Cov(N,N/k)\;+\;\frac{1}{4N},
\]
where $\Cov(\cdot,\cdot)$ is the fold covariance of \citet[Thm.~8]{nachum2026}. Hence $\MSE^{(k)}_{\mathrm{blocked}}=\Theta(\sqrt k\,r/n)$, the fold count that minimizes the MSE at $p=\tfrac12$ is $k=2$ for large $n$, and $\min_k \MSE_{\mathrm{blocked}}=\big(\tfrac14+\tfrac{1}{2\pi}\big)\tfrac rn+o(r/n)$, a factor $1+2/\pi$ above a fresh holdout of size $n$ on the same field.
\end{theorem}
 
\begin{proof}
With $r\mid m$, every fold is a union of whole blocks, so $X_i=r A_i$ where $A_i$ is the number of $1$-labeled blocks among the $m/r$ blocks of fold $i$, and likewise $Y_{-i}=r(\sum_j A_j-A_i)$ and the threshold $\theta=(n-m)/2=r\cdot(N-m/r)/2$. Every quantity entering $(\Lhat_i)_i$ and the target is a function of $(A_1,\dots,A_k)$ alone, with all counts and thresholds scaled by the common factor $r$. The $A_i$ are the label counts in the folds of an i.i.d.\ $\mathrm{Ber}(p)$ sample of size $N$, with folds of size $m/r$.
\end{proof}

The reduction is exact in law, so \emph{every} statement of the i.i.d.\ theory transfers to blocked folds by the substitution $n\mapsto n/r$. The interest therefore lies in random folds.
 
\subsection{Sufficiency and a coupling identity for random folds}
 
Under a random fold assignment the fold estimates are coupled twice over. The training sets overlap (data reuse, as in the i.i.d.\ theory) \emph{and} individual blocks straddle folds, so validation labels are correlated with training labels. Two structural observations make this tractable. The first is a sufficiency reduction, which also gives a simulator with cost $O(k)$ per sample.

\begin{lemma}[Sufficiency]
\label{lem:sufficiency}
For $\Amaj$ under random folds, the joint law of $(\Lhat_1,\dots,\Lhat_k,\,L(\Amaj(S_n)))$ is a function of $(S,X_1,\dots,X_k)$, where $S=\sum_jB_j\sim\mathrm{Bin}(N,p)$ and, conditionally on $S$, $(X_1,\dots,X_k)$ is the multivariate hypergeometric split of the $rS$ one-labels into $k$ cells of size $m$. In particular, conditionally on the labels, the fold counts do not depend on the block structure, and the blocks enter only through the law of $S$.
\end{lemma}

\begin{proof}
Given the labels, the multiset of site labels is fixed with $rS$ ones, and a uniform partition of sites into folds induces the stated split of the ones, regardless of how the ones are grouped into blocks. All fold estimates and the target are functions of $(X_i)_i$ and $\sum_iX_i=rS$. Indeed $Y_{-i}=rS-X_i$, and $\Lhat_i=\frac{X_i}{m}\ind{Y_{-i}\le\theta}+\frac{m-X_i}{m}\ind{Y_{-i}>\theta}$.
\end{proof}

The second observation is an identity for the coupling between a validation fold and its training majority. Let $C_j$ be the number of sites of block $j$ in fold $1$. Then $C=(C_1,\dots,C_N)$ is multivariate hypergeometric ($N$ groups of size $r$, sample size $m$). Let $w_j:=r-C_j$ be block $j$'s contribution to the training set of fold $1$, and let $Y_{-j}:=\sum_{\ell\neq j}w_\ell B_\ell$.
 
\begin{lemma}[Coupling identity]
\label{lem:coupling}
For $\Amaj$ under random folds at $p=\tfrac12$, for every $n,r,k$,
\[
\begin{aligned}
&\E\big[\Lhat_{\mathrm{CV}}\big]-\tfrac12\\
&\qquad=\;-\,\frac{1}{2m}\;\E_{C}\Big[\sum_{j=1}^{N}C_j\,\Prob\big(\theta-w_j<Y_{-j}\le\theta\,\big|\,C\big)\Big].
\end{aligned}
\]
\end{lemma}
 
\noindent Proof in \cref{app:bias}.

The identity has the same shape as Lemma~18 of \citet{nachum2026} with two changes that encode the spatial coupling. The binomial point mass becomes an \emph{interval} mass of a weighted Bernoulli sum, and the interval width $w_j$ is the portion of block $j$ that leaked into training. At $r=1$, $C_jw_j\equiv0$ and the bias vanishes identically, which recovers the unbiasedness of the i.i.d.\ case.
 
\begin{theorem}[Bias of random folds]
\label{thm:bias}
Fix $k\ge2$ and let $r=r_n$ satisfy $2\le r\le c\,(n/\log n)^{1/3}$. Then, with $\lambda=1-1/k$,
\[
\E\big[\Lhat_{\mathrm{CV}}\big]-\tfrac12\;=\;-\,\frac{(r-1)\sqrt{\lambda}}{\sqrt{2\pi n\,\big(1+(r-1)\lambda\big)}}\;\big(1+o(1)\big),
\]
and the bias is $0$ at $r=1$. The magnitude is strictly increasing in $k$, so leave-one-out is the most optimistic scheme, with limiting magnitude $(r-1)/\sqrt{2\pi nr}$ as $k\to\infty$.
\end{theorem}
 
\begin{proof}[Proof sketch]
We evaluate the identity of \cref{lem:coupling} in two steps. First, the interval $(\theta-w_j,\theta]$ is centered at the conditional mean of $Y_{-j}$ (since $\E[Y_{-j}\mid C]=\theta-w_j/2$), so a local limit theorem for the integer-weighted Bernoulli sum $Y_{-j}$ gives $\Prob(\text{interval}\mid C)=w_j/\sqrt{2\pi\sigma^2}\cdot(1+o(1))$ with $\sigma^2=\frac14\sum_\ell w_\ell^2$. The matching of the interval width to the lattice weight makes the leading term insensitive to lattice effects. The required LLT uses the symmetry of the summands. All odd cumulants vanish, so the central expansion is accurate to fourth order. Away from the origin, we control the characteristic function through the elementary pair inequality $\sin^2x+\sin^2(x+h)\ge 2d(h)^2/\pi^2$ applied to adjacent weight values, and this step is where the stated range of $r$ enters. Second, hypergeometric moments give $\E[C_j(r-C_j)]=r(r-1)\frac{m(n-m)}{n(n-1)}$, where the factor $r-1$ is exact. A bounded-difference argument on the assignment of sites shows that $\sigma^2$ concentrates at $\frac n4\lambda(1+(r-1)\lambda)$. Assembling and simplifying yields the display, and monotonicity in $k$ is elementary from the formula. Full details in \cref{app:bias}.
\end{proof}
 
\subsection{The limiting MSE of random folds}

At $p=\tfrac12$ the target equals $\tfrac12$ and the MSE is a pure second moment, for which CLT-level tools suffice. By \cref{lem:sufficiency} and a joint central limit theorem for the hypergeometric split \citep{bolthausen1984}, the standardized error converges to an explicit Gaussian functional. With $Z\sim N(0,1)$ independent of exchangeable standard normals $(V_1,\dots,V_k)$ satisfying $\sum_iV_i=0$ and pairwise correlation $-1/(k-1)$, and $c:=\sqrt{(k-1)r}$,
\begin{equation}
\label{eq:Frep}
\begin{aligned}
n\cdot\MSE^{(k)}_{\mathrm{rand}}\;&\longrightarrow\;\Fr(r,k)\\
:=\;\E\Big[\Big(\tfrac1k\sum_{i=1}^k&\big(\sqrt r\,Z+\sqrt{k-1}\,V_i\big)\\
&\times\big(\ind{V_i<cZ}-\tfrac12\big)\Big)^{2}\Big].
\end{aligned}
\end{equation}
 
\begin{theorem}[Closed-form MSE of random folds]
\label{thm:mse}
For all $r\ge1$, $k\ge2$, the limit \eqref{eq:Frep} admits the closed form
\[
\Fr(r,k)\;=\;\frac{r+k-1}{4k}\;+\;\frac{k-1}{4k}\,E_4(r,k),
\]
where $E_4(r,k)$ is an explicit sum of arcsine terms, displayed in full in \cref{app:mse}.
It has the following special cases and consequences.
\begin{enumerate}
\item[(a)] At $k=2$, $\Fr(r,2)=\dfrac14+\dfrac{(r-1)\arctan\sqrt r+\sqrt r}{2\pi}$.
\item[(b)] At $r=1$, $\Fr(1,k)=\dfrac14+\dfrac{k-1}{2\pi\sqrt{2k-3}}$.
\item[(c)] The bias of \cref{thm:bias} can be recovered from the representation.
\item[(d)] As $r\to\infty$,
  $\Fr(r,k)=\tfrac r4+\tfrac{\sqrt{k/2}}{2\pi}\big(1+\tfrac1{3(k-1)^2}\big)r^{-1/2}+O(r^{-3/2})$.
\item[(e)] The maximum over $k$ is at leave-one-out, as for the bias, though $\Fr(r,\cdot)$ is not monotone once $r\gtrsim50$.
\end{enumerate}
\end{theorem}
 
\noindent\emph{Idea.} Since $(\ind{V_i<cZ}-\tfrac12)^2\equiv\tfrac14$, the diagonal of \eqref{eq:Frep} is $\tfrac{r+k-1}{4k}$, and the cross terms reduce to standard expectations of signs of correlated Gaussians. Proof in \cref{app:mse}.
 
\begin{corollary}[The data-reuse gap is the price of fold independence]
\label{cor:identity}
At $p=\tfrac12$ and $k=2$,
\[
\lim_{r\to\infty}\frac{\MSE^{(2)}_{\mathrm{rand}}}{\MSE^{(2)}_{\mathrm{blocked}}}
=\frac{1/4}{1/4+1/2\pi}=\frac{\pi}{\pi+2}=\Big(1+\frac2\pi\Big)^{-1}.
\]
The factor $1+2/\pi$ is the data-reuse gap of \citet[Cor.~11]{nachum2026}, by which two-fold CV exceeds a fresh holdout. Under random folds the fold estimates become perfectly correlated and collapse to the resubstitution error of majority, its error on its own training sample. At $p=\tfrac12$ this has the MSE of a fresh holdout of size $n$, namely $\E[(\min(\hat p,1-\hat p)-\tfrac12)^2]=\Var(\hat p)$. So random folds pay no data-reuse penalty. The gap comes instead from the independence of blocked folds, which keeps their estimates from collapsing.
\end{corollary}
 
At $p=\tfrac12$ the target risk is constant, so the systematic optimism of random folds (\cref{thm:bias}) costs nothing in mean-squared error, and random folds are more accurate. The minimax question is whether this survives once $p$ leaves $\tfrac12$ and the target risk becomes random.
 
\section{Critical regime and minimax reversal}
\label{sec:minimax}
 
To decide the minimax comparison we must leave $p=\tfrac12$ and enter the regime where the learned hypothesis is uncertain and the target risk moves. On the block field the relevant scale is $|p-\tfrac12|\asymp\sqrt{r/n}$, the critical window of \citet{nachum2026} rescaled to the effective sample size $N=n/r$. We parametrize $p=\tfrac12+\mu\,\sigma_G$ with $\sigma_G=\sqrt{pqr/n}$ and $q=1-p$, so that $\mu$ is the standardized signal, and study the limit as $n\to\infty$ with $\mu,r,k$ fixed. The target $L(\Amaj(S_n))=p+(1-2p)H$, with $H=\ind{\hat p>\tfrac12}$, is now random. We take Gaussian limits of both estimators in this window, compute the worst case over $p$ for each fold geometry, and compare.
 
\paragraph{Limit representations.} We standardize the field fluctuation as $\tilde Z\sim N(\mu,1)$ and the fold fluctuations as $(V_i)$ (exchangeable, $\sum_iV_i=0$, correlation $-1/(k-1)$, independent of $\tilde Z$). The standardized error of each scheme then converges to an explicit functional. For blocked folds the problem is the i.i.d.\ one at sample size $n/r$ (\cref{thm:reduction}), so a common factor $r$ comes out of the MSE, and
\begin{equation}
\label{eq:limits}
\begin{aligned}
n\cdot\MSE_{\bullet}\longrightarrow
\E\Big[\Big(\tfrac1k\textstyle\sum_i\big[&{-}\big(a\tilde Z+\sqrt{k-1}V_i\big)\\
&\times\big(\ind{V_i<b\tilde Z}-\tfrac12\big)\\
&+\tfrac{a\mu}2\sgn\tilde Z\big]\Big)^2\Big],
\end{aligned}
\end{equation}
with $(a,b)=(1,\sqrt{k-1})$ for blocked folds, where the limit is $r\cdot\Phic(k,\mu)$, and $(a,b)=(\sqrt r,c)$ for random folds, where it is $\Fr(r,k,\mu)$. Under random folds, splitting at the level of sites averages the block noise \emph{within} each fold, which shrinks the fold deviations by $\sqrt r$.
(At $\mu=0$ these reduce to $r\,\Phic(k,0)=r\,\Fr(1,k)$ and $\Fr(r,k,0)=\Fr(r,k)$ of \cref{sec:exact}.)
 
\subsection{The blocked-fold worst case is tilted}

\begin{theorem}[Closed form at $k=2$ and the worst-case tilt]
\label{thm:phi2}
For all $\mu\in\mathbb R$, with $e:=\mathrm{erf}(\mu/2)$ and $g:=\tfrac{2}{\sqrt\pi}e^{-\mu^2/4}$,
\[
\Phic(2,\mu)\;=\;\frac14\Big[\,1+\frac{g^2}{2}+\mu\,g\,e+\frac{\mu^2}{2}\big(1-e^2\big)\Big].
\]
Consequently $\Phic(2,0)=\tfrac14(1+2/\pi)$, $\Phic(2,\mu)\to\tfrac14$ as $|\mu|\to\infty$, and $C^*(2):=\sup_\mu\Phic(2,\mu)$ is attained at $\mu^*=1.62158\ldots$ with $C^*(2)=0.614719\ldots$, the root of an explicit transcendental equation. The worst-case distribution for cross-validating majority at $k=2$ is therefore \emph{tilted} away from $p=\tfrac12$.
\end{theorem}
 
\noindent\emph{Idea.} At $k=2$, $V_2=-V_1$, and two rotations of $(\tilde Z,V_1)$ into independent Gaussians make the functional explicit. Proof in \cref{app:phi2}.
 
For general $k$ we evaluate $C^*(k)=\sup_\mu\Phic(k,\mu)$ numerically from \eqref{eq:limits}, since each $\Phic(k,\mu)$ is a low-dimensional Gaussian integral. \cref{tab:Cstar} reports the values. The maximizing tilt $\mu^*$ decreases with $k$ and reaches $0$ between $k=6$ and $k=7$, beyond which $C^*(k)=\Phic(k,0)=\Fr(1,k)$ in closed form. For many folds the balanced distribution is already worst, while for few folds the worst case is a critically tilted $p$. Small-$k$ CV is fragile there, because the majority learned on a fold's training set easily disagrees with the full-sample majority, which sets the target.

\begin{center}
\small
\setlength{\tabcolsep}{2.2pt}
\begin{tabular}{c|ccccccc}
$k$ & 2 & 3 & 4 & 5 & 6 & 8 & 10\\\hline
$C^*(k)$ & $0.6147$ & $0.5205$ & $0.5010$ & $0.5033$ & $0.5169$ & $0.5590$ & $0.5974$\\
$\mu^*(k)$ & $1.62$ & $1.30$ & $1.06$ & $0.82$ & $0.49$ & $0.00$ & $0.00$\\
\end{tabular}
\captionof{table}{The blocked-fold minimax constant $C^*(k)=\sup_\mu\Phic(k,\mu)$ and its maximizing tilt, by quadrature. The minimum over $k$ is at $k=4$, with $C^*(4)=0.50103$.}\label{tab:Cstar}
\end{center}
 
\subsection{Random folds collapse to the plug-in estimator uniformly}
 
\begin{theorem}[Uniform plug-in collapse]
\label{thm:randcollapse}
For every fixed $k\ge2$, $\;\sup_{\mu\in\mathbb R}\big|\Fr(r,k,\mu)/r-\tfrac14\big|\le C(k)/r$. Consequently $\sup_p n\cdot\MSE_{\mathrm{rand}}=\tfrac r4\,(1+O(k/r))$.
\end{theorem}
 
\noindent\emph{Idea.} As $c=\sqrt{(k-1)r}\to\infty$ every fold's majority agrees with the full-sample majority, the fold deviations cancel in the average, and the error is confined to an event of probability $O(1/\sqrt r)$, uniformly in $\mu$. Proof in \cref{app:collapse}.

Thus random folds act as the plug-in estimator $\hat p\wedge(1-\hat p)$ at every $p$. Their fold hypotheses cannot disagree with the full-sample majority, because splitting at the level of sites leaves each fold's training set with essentially the full field's label balance. \cref{thm:bias} showed that leakage makes random folds optimistic, and this optimism is what motivates spatial CV. For majority, it is confined to a window of width $O(\sqrt{r/n})$ around $p=\tfrac12$ and costs only a lower-order term in MSE.
 
\subsection{Minimax reversal and refining the i.i.d.\ landscape}
 
Combining the two theorems gives the minimax comparison for the majority algorithm, and a reduction extends it to other ERMs on a worst-case field.
 
\begin{theorem}[Minimax reversal for the majority algorithm]
\label{thm:reversal}
For the majority algorithm on the block field, with suprema over $p\in[0,1]$, $\sup_p n\cdot\MSE_{\mathrm{blocked}}^{(k)}\to r\,C^*(k)$, while $\sup_p n\cdot\MSE_{\mathrm{rand}}^{(k)}\to\sup_\mu\Fr(r,k,\mu)=\tfrac r4\big(1+O(k/r)\big)$. As $r\to\infty$ the ratio of the two tends to $4C^*(k)\ge 2$ (\cref{tab:Cstar}), with $4C^*(2)=2.4589\ldots$ and $\min_k 4C^*(k)=4C^*(4)=2.0041\ldots$. Numerically, random folds dominate at every $r\ge2$, by a factor increasing in $r$ (at $r=1$ the two geometries coincide). For any ERM over a class with two hypotheses disagreeing at a point $x_0$, the same holds with suprema over the fields supported on $x_0$.
\end{theorem}

\begin{proof}
The two displays are \cref{thm:phi2,thm:randcollapse} and \cref{tab:Cstar}. For the reduction, take the field supported on a single feature $x_0$ at which $h_0(x_0)\neq h_1(x_0)$ for some $h_0,h_1\in\cH$, with block labels $\mathrm{Ber}(p)$ on $\{h_0(x_0),h_1(x_0)\}$. Away from ties, empirical risk minimization forces the prediction at $x_0$ to follow the training majority, so the ERM reduces to majority under both fold geometries (ties affect only lower-order terms), as in \citet[Cor.~10]{nachum2026}. The bound $4C^*(k)\ge2$ is proved for $k=2$ and $k\ge6$ and holds by quadrature for $3\le k\le5$.
\end{proof}

Because blocked folds are the i.i.d.\ problem at sample size $N=n/r$ (\cref{thm:reduction}), the blocked-fold half of this analysis is also a statement about the i.i.d.\ setting of \citet{nachum2026}. It differs from their conclusions in two ways.

\begin{corollary}[Refinement of the i.i.d.\ minimax landscape]
\label{cor:nachumrefine}
For cross-validating the majority algorithm in the i.i.d.\ binary model, the worst-case label distribution under the minimax criterion $\max_D$ is tilted, with $p^*=\tfrac12+\mu^*(k)/\sqrt{4N}$ and $\mu^*(k)>0$ for $k\le6$, rather than balanced at $p=\tfrac12$. The fold count that is optimal under $\min_{k}\max_D$ is $k=4$, with constant $C^*(4)=0.50103\ldots$ (by quadrature). The $k=2$ optimum of \citet{nachum2026} is the optimum at the fixed distribution $p=\tfrac12$. Small $k$ is fragile at tilted $p$ and large $k$ at balanced $p$, and $k=4$ balances the two.
\end{corollary}
  
\section{Memorization dichotomy}
\label{sec:dichotomy}

By \cref{thm:reversal}, random folds are more accurate for an algorithm that cannot memorize. We now show the ranking inverts, by an unbounded factor, for an algorithm that can. The mechanism is leakage of feature identity rather than of labels. Under random folds, most validation sites have a site of the same block in training, and an algorithm that memorizes features returns the stored label. Under blocked folds no such site exists, so the interpolator falls back on its default and behaves like majority. This is where features enter, and each block $j$ now carries a feature $U_j\sim\nu$ (atomless), shared by its sites, independent of the label $B_j$. On a feature seen in training, the block interpolator $\Amem$ returns the training label of that feature. On an unseen feature, it returns its default, the majority label of the training set. It is an ERM over all measurable classifiers and the natural memorizing counterpart of majority.
 
\begin{lemma}[Blocked folds reduce the interpolator to its default]
\label{lem:memcont}
Under aligned blocked folds, every validation feature of fold $i$ belongs to a block held out of $S_{-i}$, hence is unseen, so $\Amem(S_{-i})$ predicts it by its default. Therefore the fold estimates of $\Amem$ under blocked folds coincide with those of $\Amaj$, and $\MSE_{\mathrm{blocked}}(\Amem)=\MSE_{\mathrm{blocked}}(\Amaj)$ identically. Moreover a fresh draw's feature is a.s.\ unseen, so $L(\Amem(S_n))=p+(1-2p)H=L(\Amaj(S_n))$.
\end{lemma}

\begin{lemma}[Random folds leak the answer to the interpolator]
\label{lem:memrand}
Under random folds, a validation site's block is absent from the training set of its fold only if the other $r-1$ sites of its block were all assigned to the same fold. This event has probability $\pi:=\prod_{t=1}^{r-1}\frac{m-t}{n-t}\to (m/n)^{r-1}= k^{-(r-1)}$, a constant in $(0,\tfrac12]$. On the complementary event the site's feature was seen, and $\Amem(S_{-i})$ returns its label, contributing zero loss. On the event itself $B$ is independent of $S_{-i}$, so at $p=\tfrac12$, $\E[\Lhat_{\mathrm{CV}}(\Amem)]=\pi/2$ against a target of $\tfrac12$.
\end{lemma}
 
\begin{theorem}[Dichotomy]
\label{thm:dichotomy}
On the block field with block features, taking suprema over $p$, the normalized worst-case MSE of $k$-fold cross-validation is
\[
\begin{array}{l|cc}
 & \text{blocked folds} & \text{random folds}\\\hline
\Amaj & r\,C^*(k) & \tfrac r4\big(1+O(\tfrac kr)\big)\\
\Amem & r\,C^*(k) & \ge\tfrac n4\big(1-k^{-(r-1)}\big)^2
\end{array}
\]
In particular, at $p=\tfrac12$, $\MSE_{\mathrm{rand}}(\Amem)\to\tfrac14(1-k^{-(r-1)})^2\ge\tfrac1{16}$, which lower-bounds the supremum. Random-fold cross-validation of the interpolator is first-order inconsistent, with a $\Theta(1)$ optimistic error that does not vanish with $n$. Which fold geometry is better is thus decided by whether the algorithm can memorize blocks, not by the data alone.
\end{theorem}

\begin{proof}
The blocked column is \cref{lem:memcont} composed with \cref{thm:reversal}. For the random column with $\Amem$, by \cref{lem:memrand} at $p=\tfrac12$, $\Lhat_{\mathrm{CV}}\to\pi/2$ in probability (blocks that lie entirely in one fold contribute $\mathrm{Ber}(\tfrac12)$ errors, and their number concentrates) while the target is $\tfrac12$, so $\MSE\to\tfrac14(1-\pi)^2$, $\pi=k^{-(r-1)}$. The $\Amaj$ random entry is \cref{thm:reversal}.
\end{proof}
 
In practice one may not know whether the algorithm memorizes, so we take the worst case over both algorithms. The two possible mistakes then have very unequal costs.
 
\begin{corollary}[Blocked folds are the minimax-safe choice]
\label{cor:safedefault}
Over the algorithm family $\{\Amaj,\Amem\}$ and all $p$, the worst-case $n\cdot\MSE$ of blocked folds tends to $r\,C^*(k)$, whereas that of random folds is asymptotically at least $\tfrac n4(1-k^{-(r-1)})^2\ge\tfrac n{16}$. Choosing blocked folds when random folds were optimal costs a factor of at most $4C^*(k)$, which is at most $2.46$ for $k\le10$ (\cref{tab:Cstar}). Choosing random folds when blocked folds were optimal costs a factor $\Theta(n/r)$. Blocked folds are therefore minimax-optimal over this two-algorithm family, and $4C^*(k)$ is the bounded price of that robustness.
\end{corollary}
 
\paragraph{Misaligned and undersized blocks.} The guarantee survives imperfect alignment. If contiguous folds cut blocks, each fold boundary splits at most one block, so at most a $2k(r-1)/n$ fraction of validation sites share a block with a training site. For $\Amem$ these sites contribute at most $2k(r-1)/n$ to $\Lhat_{\mathrm{CV}}$, which is negligible next to its $\Theta(\sqrt{r/n})$ error. Underestimating the range is more costly. If folds are built from blocks of size $b$ dividing $r$, assigned to folds at random, the sub-blocks form a block field with block size $r/b$. \cref{thm:dichotomy} then applies with $r$ replaced by $r/b$, and at $p=\tfrac12$ we get $\MSE_{\mathrm{rand}}(\Amem)\to\tfrac14\big(1-k^{-(r/b-1)}\big)^2$. This interpolates between random folds at $b=1$ and blocked folds at $b=r$, where the leak vanishes.

The phenomenon comes from the features. At $p=\tfrac12$ the labels alone make random folds better (\cref{sec:minimax}). The leakage of random folds becomes a first-order error only for an algorithm that memorizes seen features. The applied literature has observed informally that the case for spatial cross-validation rests on the learner's capacity, not on the dependence itself \citep{little2017}. Our model makes this observation precise.

\section{Extrapolation stability and the limits of validation}
\label{sec:general}

\cref{cor:safedefault} covers only a two-algorithm family. For arbitrary ERMs, we find a hard floor on what any scheme can achieve and an impossibility result for unrestricted algorithms. The key observation is that blocked folds score an algorithm only on features it has not seen. Majority and the block interpolator both predict a constant there. A general algorithm can predict anything on unseen features, so what matters is whether those predictions change between the fold models and the full-sample model. This condition, extrapolation stability, separates algorithms with accurate blocked-fold estimates from adversarial ones.
 
\begin{lemma}[Holdout floor]
\label{lem:floor}
For the majority algorithm on the block field, any estimator $\hat T(S_n)$ of $L(\Amaj(S_n))$ has $\sup_p\E[(\hat T-L(\Amaj(S_n)))^2]\ge c_0\,r/n$ for an absolute constant $c_0$ (our proof gives $c_0=1/128$). The plug-in estimator achieves $r/(4n)$, so the minimax rate for estimating the risk is $\Theta(r/n)$.
\end{lemma}
 
The proof (\cref{app:floor}) turns any estimate of $L=H+p(1-2H)$ into one of $p$ and applies a two-point Le~Cam argument.

This floor is the counterpart, for risk estimation, of the floor for learning on a dependent field \citep{young2026}. It shows that the random-fold constant $r/4$ (\cref{thm:randcollapse}) and our blocked-fold constants are unimprovable up to constant factors.
 
\paragraph{Both sides hold for general ERMs.} The two sides of the dichotomy extend beyond the two canonical algorithms. The majority side is the reduction in \cref{thm:reversal}. For the memorization side, no assumption on tie-breaking is needed at $p=\tfrac12$.
 
\begin{theorem}[General memorization]
\label{thm:genmem}
Let $\cA$ be any ERM over a class that shatters a set of $\Omega(N^2)$ feature values, and consider the block field with features drawn from that set and labels $\mathrm{Ber}(\tfrac12)$. Then under random folds $\MSE(\cA)\to\tfrac14\big(1-k^{-(r-1)}\big)^2$, the same limit as for $\Amem$.
\end{theorem}
 
\begin{proof}
Shattering forces zero empirical risk, so on any seen feature $\cA(S_{-i})$ returns the training label. A block is seen in training with probability $1-\pi$, as in \cref{lem:memrand}. At $p=\tfrac12$ the target equals $\tfrac12$ for every hypothesis (the population risk of any classifier on label-independent features is $\tfrac12$), so tie-breaking on unseen features is irrelevant to the target. A block that lies entirely in one fold has a label independent of that fold's training set. Its sites are misclassified with probability $\tfrac12$ whatever it predicts on unseen features, so $\Lhat_{\mathrm{CV}}\to\pi/2$.
\end{proof}
 
The safe-default guarantee of \cref{cor:safedefault} does not hold for all algorithms, and the obstruction is fundamental rather than a deficiency of cross-validation.
 
\begin{proposition}[No scheme certifies unrestricted interpolation]
\label{prop:impossible}
There exist two interpolating ERMs $\cA,\cA'$ on the block field with the following property. For every sub-training set, the sample and the algorithm's predictions at sample features have the same joint law under $\cA$ and $\cA'$, so no validation scheme computed from these quantities can distinguish them. Yet their population risks satisfy $|L(\cA(S_n))-L(\cA'(S_n))|=|1-2p|$. Consequently, for $p$ bounded away from $\tfrac12$, no validation scheme has worst-case MSE $o(1)$ over the class of interpolating ERMs.
\end{proposition}

The two algorithms differ only in their predictions on fresh features, which are unobservable from $S_n$ (proof in \cref{app:impossible}).

\paragraph{Extrapolation stability and parity construction.} A single adversarial ERM shows which condition is needed. The \emph{parity construction} predicts a single constant on unseen features (its \emph{extrapolant}), $0$ or $1$ according to the parity of the training size. With $n$ even and $n-m$ odd, every fold hypothesis extrapolates one way and the full-sample hypothesis the other, giving $\MSE=(1-2p)^2$. Since its extrapolant is a single constant, no capacity condition can exclude it. It violates \emph{extrapolation stability}, the leave-$m$ hypothesis stability of the algorithm's predictions on unseen features, measured by
\[
\beta_{\mathrm{ext}}:=\E\big[(\bar q_{-\cdot}-q_n)^2\big],\qquad q_h:=\Prob_{U\sim\nu}\big(h(U)=1\big),
\]
where $q_n$ is the probability that the full-sample hypothesis predicts $1$ on a fresh feature and $\bar q_{-\cdot}$ is the average of the same quantity $q_{-i}$ over the fold hypotheses. A second family of adversaries manipulates the cross-fold covariance by targeting the held-out region. Such adversaries are ruled out in the i.i.d.-feature model, because the training set carries no information about which features will be scored. Majority itself achieves the largest possible coupling between folds at $k=2$, and these adversaries become possible only when folds partition feature space (\cref{app:J}).

\begin{theorem}[Blocked cross-validation under extrapolation stability]
\label{thm:J}
For any algorithm on the i.i.d.-feature block field, under aligned blocked folds,
\[
\Big|\sqrt{\MSE_{\mathrm{blocked}}}-|1-2p|\sqrt{\beta_{\mathrm{ext}}}\Big|\;\le\;\sqrt{\frac{kr}{4n}}.
\]
In particular $\MSE_{\mathrm{blocked}}\le\frac{kr}{2n}+2(1-2p)^2\beta_{\mathrm{ext}}$, and, for $kr=o(n)$, blocked cross-validation is consistent if and only if $(1-2p)^2\beta_{\mathrm{ext}}\to0$. The parity construction, whose extrapolant is a constant, attains $\beta_{\mathrm{ext}}=1$, so no capacity condition can replace stability. Conversely, if $|1-2q_n|\ge\delta$ almost surely, every estimator of $L(\cA(S_n))$ has worst-case mean-squared error at least $\delta^2 r/(128\,n)$.
\end{theorem}
 
The error splits into a conditionally centered fold term of norm at most $\sqrt{kr/4n}$ and the drift $(1-2p)(\bar q_{-\cdot}-q_n)$, and the triangle inequality gives the two-sided bound. For the lower bound, $L=q_n+p(1-2q_n)$, so any estimate of $L$ yields one of $p$, and the two-point argument of \cref{lem:floor} applies. The condition holds with $\delta=1$ for every constant extrapolant, including the block interpolator and the parity construction. We do not claim the factor $k$ is tight. Proof in \cref{app:J}.

Capacity conditions are not vacuous. They matter for a different fold geometry. When folds partition feature space rather than blocks (spatial cross-validation with features that encode location), a fold's validation features are drawn from $\nu$ restricted to the held-out cell, not from $\nu$. The algorithm can then infer the held-out region from the gap in its training features and behave differently there.
 
Under folds that partition feature space, an ``interval construction'' violates \cref{thm:J} by a factor $k^2$, and a condition that keeps the class from singling out the held-out cell repairs it (\cref{prop:J2}).

This can be seen as a formal analog of the extrapolation-vs-interpolation critique of \citet{wadoux2021} and \citet{rabinowicz2020}. With feature-space folds, cross-validation estimates a shifted, extrapolation risk, and only a restriction on the class ties it back to the target. Our analysis and the applied blocking prescription share the block model. There, \cref{thm:J} shows that what matters is the stability of predictions on unseen features, the counterpart of the on-sample stability studied in the classical literature.

\section{Discussion}
\label{sec:discussion}

The applied literature frames blocking as a response to spatial autocorrelation. It argues that dependence leaks information, so we should hold out blocks. Yet at $p=\tfrac12$, where the label field alone carries the dependence and the algorithm cannot memorize, random folds are strictly better. They match a fresh holdout, while blocked folds incur the data-reuse gap of \citet{nachum2026}. The leakage that motivates blocking exists but, for a learner that cannot memorize, matters only in a window of width $\Theta(\sqrt{r/n})$ around $p=\tfrac12$, and even there costs only a lower-order term in mean-squared error (\cref{thm:reversal}). The failure that blocking is designed to avert appears only once the algorithm can memorize seen blocks through their features. It is then first-order, since random-fold cross-validation of an interpolator is inconsistent (\cref{thm:dichotomy}).

The debate between record-wise and subject-wise cross-validation in clinical machine learning \citep{saeb2017,little2017} is mathematically the same dichotomy, with the subject in the role of our correlated block. Record-wise evaluation fails through leakage of subject identity, not through correlation, as \cref{thm:dichotomy} shows. What recommends spatial cross-validation is not bias, since at $p=\tfrac12$ blocked folds are unbiased and the optimism of random folds costs nothing in mean-squared error. The case rests on the asymmetry of \cref{cor:safedefault}. Using blocked folds when they were unnecessary costs a factor of at most $4C^*(k)\le 2.46$ for $k\le 10$, while using random folds when blocked folds were needed risks a factor $\Theta(n/r)$. Beyond these two algorithms the conclusion extends. Blocked folds are accurate for every extrapolation-stable learner (\cref{thm:J}), random folds fail for every ERM rich enough to memorize (\cref{thm:genmem}), and for learners with unstable extrapolation no scheme can succeed in general (\cref{prop:impossible}).

\begin{figure}[t]
\centering
\includegraphics[width=\columnwidth]{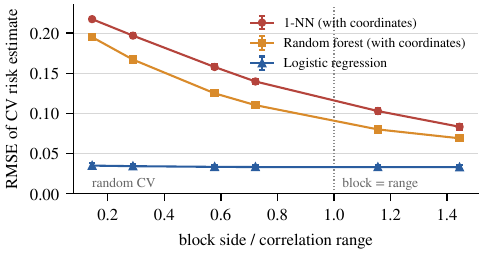}
\caption{Error of $k$-fold risk estimates on a smooth Gaussian random field, as blocks grow from single sites (random CV) past the correlation range. Blocks are assigned to folds at random. Error bars are $\pm2$ standard errors over 300 replications.}
\label{fig:sim}
\end{figure}

The theorems are proved on the block field, so their constants need not transfer to smoother dependence. The memorization mechanism should transfer, since it needs only a validation site with a training neighbor of nearly the same features. \cref{fig:sim} checks this on a smooth Gaussian random field ($40\times40$ sites, correlation range about $7$ sites, $k=4$, $300$ replications), with risk measured on a fresh, independent field. For a random forest and 1-NN that use coordinates, random folds underestimate risk by about $0.2$, and the error falls steadily as blocks grow toward and past the correlation range. For logistic regression, which cannot memorize locations, the two schemes are about equally accurate. The simulation thus supports the memorization mechanism. The predicted advantage of random folds for non-memorizers is a bounded factor in a narrow regime, below the resolution of this experiment (details in \cref{app:sim}).

Two questions seem open. First, our control of the bias (\cref{thm:bias}) is proven only for $r\le c\,(n/\log n)^{1/3}$, a limitation of the local limit theorem. Closing the gap to the numerically supported $r\asymp\sqrt n$ requires an equidistribution estimate for weighted lattice sums. Second, \cref{thm:J} may not be tight in its constants. A sharp bound over a rich class of algorithms would tell a practitioner what blocking costs for their learner.

\bibliography{aaai2027}


\appendix
\onecolumn
\crefalias{section}{appendix}
\crefalias{subsection}{appendix}

\section{Local limit theorem and proof of \cref{thm:bias}}
\label{app:bias}
 
Throughout this appendix we write $d(y):=\mathrm{dist}(y,\pi\mathbb Z)$, and $C,c$ denote absolute positive constants that may change from line to line.
 
\begin{lemma}[Interval local limit theorem for integer-weighted Bernoulli sums]
\label{lem:LLT}
Let $w_1,\dots,w_M$ be integers in $[1,r]$ with multiplicities $m_a:=\#\{\ell:w_\ell=a\}$ satisfying the adjacent-mass condition $\sum_{a\ge1}\min(m_a,m_{a+1})\ge\varepsilon M$ for some $\varepsilon\in(0,1]$. Let $B_1,\dots,B_M$ be i.i.d.\ $\mathrm{Ber}(\tfrac12)$, $Y:=\sum_\ell w_\ell B_\ell$, $\mu_Y:=\tfrac12\sum_\ell w_\ell$, $\sigma^2:=\tfrac14\sum_\ell w_\ell^2$. Then
\[
\sup_{y\in\mathbb Z}\;\Big|\Prob(Y=y)-\frac{1}{\sqrt{2\pi}\,\sigma}\,e^{-(y-\mu_Y)^2/(2\sigma^2)}\Big|\;\le\;C\,\frac{Mr^4}{\sigma^5}\;+\;C\,e^{-\varepsilon M/(32\pi^2r^2)}\;+\;C\,e^{-M/(32r^2)}.
\]
\end{lemma}
 
\begin{proof}
Since $Y$ is integer-valued, Fourier inversion gives
\[
\Prob(Y=y)=\frac{1}{2\pi}\int_{-\pi}^{\pi}e^{-i\theta(y-\mu_Y)}\phi_c(\theta)\,d\theta,
\qquad
\phi_c(\theta):=e^{-i\theta\mu_Y}\,\E e^{i\theta Y}=\prod_\ell\cos(w_\ell\theta/2),
\]
the latter real, while the Gaussian density satisfies
\[
g(y)=\frac{1}{2\pi}\int_{\mathbb R}e^{-i\theta(y-\mu_Y)}e^{-\sigma^2\theta^2/2}\,d\theta .
\]
Set $\theta_0:=1/(2r)$ and split both integrals at $\pm\theta_0$. The left side of the claim is then at most $\frac{1}{2\pi}(J_1+J_2+J_3)$ with
\[
\begin{aligned}
J_1&:=\int_{|\theta|\le\theta_0}\big|\phi_c(\theta)-e^{-\sigma^2\theta^2/2}\big|\,d\theta,\\
J_2&:=\int_{\theta_0<|\theta|\le\pi}|\phi_c(\theta)|\,d\theta,
&J_3&:=\int_{|\theta|>\theta_0}e^{-\sigma^2\theta^2/2}\,d\theta.
\end{aligned}
\]
We treat the three zones in turn.
 
\emph{Zone I.} For $|\theta|\le\theta_0$ we have $|w_\ell\theta/2|\le\tfrac14$, so every factor is positive and we may take logarithms. On $|z|\le\tfrac12$,
\[
\log\cos z=-\frac{z^2}{2}+\rho(z),\qquad
|\rho(z)|=\frac{z^4}{12}+\frac{z^6}{45}+\cdots\;\le\;\frac{z^4}{8}.
\]
Summing over $\ell$,
\[
\phi_c(\theta)=\exp\!\big(-\tfrac12\sigma^2\theta^2+R(\theta)\big),\qquad |R(\theta)|\le\frac{\theta^4}{128}\,\Sigma_4,\qquad \Sigma_4:=\sum_\ell w_\ell^4.
\]
Since $\Sigma_4\le r^2\sum_\ell w_\ell^2=4r^2\sigma^2$ and $\theta^2\le\theta_0^2=1/(4r^2)$, we also have $|R(\theta)|\le\sigma^2\theta^2/128$, so
\[
\big|\phi_c(\theta)-e^{-\sigma^2\theta^2/2}\big|\;\le\;e^{-\sigma^2\theta^2/2}\,|R(\theta)|\,e^{|R(\theta)|}\;\le\;\frac{\theta^4\Sigma_4}{128}\,e^{-\sigma^2\theta^2/4},
\]
and therefore
\[
J_1\;\le\;\frac{\Sigma_4}{128}\int_{\mathbb R}\theta^4 e^{-\sigma^2\theta^2/4}\,d\theta\;\le\;C\,\frac{\Sigma_4}{\sigma^5}\;\le\;C\,\frac{Mr^4}{\sigma^5}.
\]
 
\emph{Zone II.} From $\cos^2z=1-\sin^2z\le e^{-\sin^2z}$ we get $|\phi_c(\theta)|\le\exp(-\tfrac12 S(\theta))$ with
\[
S(\theta):=\sum_\ell\sin^2(w_\ell\theta/2)=\sum_a m_a\sin^2(a\theta/2).
\]
The elementary bound $|\sin y|\ge\tfrac2\pi d(y)$ and the triangle inequality $d(u-v)\le d(u)+d(v)$ give, for every $x$ and $h$,
\[
\sin^2x+\sin^2(x+h)\;\ge\;\frac{4}{\pi^2}\big(d(x)^2+d(x+h)^2\big)\;\ge\;\frac{2}{\pi^2}\big(d(x)+d(x+h)\big)^2\;\ge\;\frac{2}{\pi^2}\,d(h)^2.
\]
We apply this with $x=a\theta/2$ and $h=\theta/2$ to each pair of values $(a,a+1)$. Each multiplicity $m_a$ appears in at most two pairs, so
\[
S(\theta)\;\ge\;\frac12\sum_a\min(m_a,m_{a+1})\big[\sin^2(a\theta/2)+\sin^2((a+1)\theta/2)\big]\;\ge\;\frac{\varepsilon M}{\pi^2}\,d(\theta/2)^2.
\]
On $\theta_0<|\theta|\le\pi$ we have $|\theta|/2\le\pi/2$, so $d(\theta/2)=|\theta|/2>\theta_0/2=1/(4r)$, whence
\[
|\phi_c(\theta)|\le e^{-\varepsilon M/(32\pi^2r^2)}\qquad\text{and}\qquad J_2\le 2\pi\,e^{-\varepsilon M/(32\pi^2r^2)}.
\]
 
\emph{Zone III.} Since $w_\ell\ge1$, we have $\sigma^2\ge M/4$, so $\sigma^2\theta_0^2\ge M/(16r^2)$ and
\[
J_3\;\le\;\frac{4}{\sigma^2\theta_0}\,e^{-\sigma^2\theta_0^2/2}\;\le\;C\,e^{-M/(32r^2)}
\]
(absorbing the polynomial prefactor for $M\ge Cr^2$, since for smaller $M$ the stated bound exceeds $1$ and is trivial).
\end{proof}
 
\begin{corollary}[Centered-interval mass]
\label{cor:interval}
In the setting of \cref{lem:LLT}, let $I=(\mu_Y-w/2,\;\mu_Y+w/2\,]$ for an integer $1\le w\le r$ with $\mu_Y-w/2\in\mathbb Z$. Then
\[
\Prob(Y\in I)=\frac{w}{\sqrt{2\pi}\,\sigma}\,(1+\eta),\qquad |\eta|\le C\Big(\frac{r^2}{\sigma^2}+\frac{Mr^4}{\sigma^4}+\sigma\,e^{-\varepsilon M/(32\pi^2r^2)}\Big).
\]
\end{corollary}
 
\begin{proof}
$I$ contains $w$ integers, each within $r/2$ of $\mu_Y$, so the Gaussian comparison sum is
\[
\sum_{y\in I}g(y)=\frac{w}{\sqrt{2\pi}\,\sigma}\Big(1+O\big(r^2/\sigma^2\big)\Big).
\]
Adding $w\le r$ times the per-point error of \cref{lem:LLT} and dividing by $w/(\sqrt{2\pi}\sigma)$ gives the claim. We combine the two exponential terms using $\varepsilon\le1$.
\end{proof}
 
\begin{remark}[Range of validity]
\label{rem:LLTrange}
In the application below,
\[
  M \asymp N = \frac{n}{r}, \qquad \sigma^2 \asymp n,
\]
so the relative error in \cref{cor:interval} is
\[
  O\!\left(\frac{r^2}{n}\right) + O\!\left(\frac{r^3}{n}\right) + O\!\left(\sqrt{n}\; e^{-c\varepsilon n/r^3}\right).
\]
This is $o(1)$ when
\[
  r \le c\left(\frac{n}{\log n}\right)^{1/3} \qquad (\text{for fixed } \varepsilon \text{ and small enough } c),
\]
which is the range stated in \cref{thm:bias}.

The bottleneck is Zone~II at frequencies $\theta$ where many of the $w_\ell\theta/2$ lie close to multiples of $\pi$. There the adjacent-pair bound gives only
\[
  d(\theta/2)^2 \asymp r^{-2}.
\]
One could instead replace $d(\theta/2)^2$ by a term that measures the spread of the weights,
\[
  \theta^2\,\mathrm{Var}(w) \asymp \frac{\theta^2 r}{k}.
\]
This finer estimate would improve the exponent to $\varepsilon M/(rk)$ and the range to
\[
  r = o\!\left(\sqrt{\frac{n}{\log n}}\right),
\]
but it requires an equidistribution analysis of $\{w_\ell\theta/2\}$ modulo~$\pi$.

In simulations of the finite-$n$ model, the asymptotic formula of \cref{thm:bias} is accurate to within $3\%$ up to $r \asymp \sqrt{n}$ (\cref{app:verify}).
\end{remark}

\subsection{Proof of \cref{lem:coupling}}
 
\begin{proof}
Write the fold-$1$ estimate as a product,
\[
\Lhat_1=\frac12+\phi\,\psi,\qquad
\phi:=1-\frac{2X_1}{m},\qquad
\psi:=\ind{Y_{-1}>\theta}-\frac12 .
\]
Conditionally on $C$ we have $\E[X_1\mid C]=m/2$, so $\phi$ is conditionally centered and the conditional bias is a pure covariance:
\[
\E[\Lhat_1\mid C]-\frac12=\Cov(\phi,\psi\mid C)=-\frac2m\,\Cov\big(X_1,\ind{Y_{-1}>\theta}\,\big|\,C\big).
\]
Given $C$, $X_1=\sum_jC_jB_j$, so by bilinearity
\[
\Cov\big(X_1,\ind{Y_{-1}>\theta}\,\big|\,C\big)=\sum_{j=1}^{N}C_j\,\Cov\big(B_j,\ind{Y_{-1}>\theta}\,\big|\,C\big),
\]
We write $Y_{-1}=w_jB_j+Y_{-j}$, where $B_j\sim\mathrm{Ber}(\tfrac12)$ is independent of $Y_{-j}$. Each summand is then an interval mass:
\[
\begin{aligned}
\Cov\big(B_j,\ind{Y_{-1}>\theta}\,\big|\,C\big)
&=\frac14\big[\Prob(Y_{-j}>\theta-w_j\mid C)-\Prob(Y_{-j}>\theta\mid C)\big]\\
&=\frac14\,\Prob\big(\theta-w_j<Y_{-j}\le\theta\,\big|\,C\big).
\end{aligned}
\]
Averaging over $C$, and over the exchangeable folds, completes the proof.
\end{proof}
 
\subsection{Proof of \cref{thm:bias}}
 
We work from the identity of \cref{lem:coupling}. Fix fold $1$ and recall that $C=(C_1,\dots,C_N)$ is multivariate hypergeometric, with $C_j$ the number of validation sites in block $j$. Also $w_j=r-C_j$, $Y_{-j}=\sum_{\ell\neq j}w_\ell B_\ell$, and $\theta=(n-m)/2$. We need three preparatory facts.
 
\emph{(1) The interval is centered.} Since the $B_\ell$ are fair coins,
\[
\E[Y_{-j}\mid C]=\frac12\sum_{\ell\neq j}w_\ell=\frac12(n-m-w_j),
\qquad\text{so}\qquad
\theta-\E[Y_{-j}\mid C]=\frac{w_j}{2}.
\]
Hence $(\theta-w_j,\theta]$ is the interval of \cref{cor:interval} for the sum $Y_{-j}$. If its endpoints are not integers, the count of lattice points shifts by at most one, which the error term absorbs when $w_j\ge1$. Blocks with $w_j=0$ contribute nothing, since they carry the factor $C_jw_j$ (see step (3)).
 
\emph{(2) First moment.} By hypergeometric factorial moments, $\E[C_j]=rm/n$ and $\E[C_j(C_j-1)]=r(r-1)\tfrac{m(m-1)}{n(n-1)}$, whence
\[
\E\big[C_j(r-C_j)\big]=(r-1)\E[C_j]-\E[C_j(C_j-1)]=r(r-1)\,\frac{m(n-m)}{n(n-1)}.
\]
 
\emph{(3) Good event.} Write $M:=\#\{\ell\neq j: w_\ell\ge1\}$ for the number of nonzero weights, $m_a:=\#\{\ell: w_\ell=a\}$ for their multiplicities, and $\sigma_j^2:=\tfrac14\sum_{\ell\neq j}w_\ell^2$. Let $\mathcal G$ be the intersection of the events

\begin{enumerate}
\item[(a)] $\displaystyle\sum_{a\ge1}\min(m_a,m_{a+1})\ge\varepsilon_0 M$ for some $\varepsilon_0=\varepsilon_0(r,k)>0$;
\item[(b)] $M\ge N/2$;
\item[(c)] $\displaystyle\Big|\sum_j C_jw_j-\E\sum_j C_jw_j\Big|\le\Delta_n$ and $\displaystyle\Big|\sigma_j^2-\tfrac n4\lambda\big(1+(r-1)\lambda\big)\Big|\le\Delta_n+Cr^2$ for all $j$,
\end{enumerate}

where $\Delta_n:=\sqrt{Cnr^2\log n}$. We claim $\Prob(\mathcal G^c)\le Cn^{-2}$.

\emph{Concentration.} Every quantity in (a)--(c) is a function of the uniformly random assignment of sites to folds, so McDiarmid's inequality for random permutations \citep{McDiarmid1989} gives, for a statistic $F$ whose value changes by at most $b$ under a transposition of two sites,
\begin{equation}\label{eq:mcd}
  \Prob\big(|F-\E F|\ge t\big) \le 2\exp\!\left(-\frac{ct^2}{nb^2}\right).
\end{equation}
The size of $b$ differs by a factor of order $r$ between (c) and (a)--(b), and this difference fixes the range of $r$. A transposition moves $C_\ell$ by one unit in at most two blocks.

The \emph{weighted} statistics of (c) therefore have $b\le Cr$, since $C_\ell(r-C_\ell)$ and $w_\ell^2$ each move by at most $r$. Taking $t=\Delta_n$ with $C$ large makes the probability of each deviation in (c) at most $Cn^{-2}/3$.

The \emph{counting} statistics of (a)--(b) are the tally $\#\{w_\ell=0\}$, each multiplicity $m_a$, and $\sum_a\min(m_a,m_{a+1})$. Each moves by at most $4$, so $b=O(1)$ for them. At the deviation scale $t\asymp N$ required by (a)--(b), \eqref{eq:mcd} gives
\[
  2e^{-cN^2/n} = 2e^{-cn/r^2} \le Cn^{-2}
\]
throughout the stated range. If we used $b\asymp r$ for the counting statistics as well, the exponent would degrade to $n/r^4$, confining the argument to
\[
  r = o\!\left(\left(\frac{n}{\log n}\right)^{1/4}\right).
\]
That range is tighter than the Zone~II bottleneck of \cref{rem:LLTrange}, so it would become the binding constraint. With bounded difference $O(1)$, \cref{rem:LLTrange} remains the only constraint.

\emph{Verification of (c) and (b).} Condition (c) follows from \eqref{eq:mcd} applied to $\sum_j C_jw_j$ and to $\sigma_j^2$, and the additive $Cr^2$ absorbs the omitted $j$th term. For (b),
\[
  \E\#\{w_\ell=0\} = N\Prob(C_1=r) \le N\left(\frac{m}{n}\right)^{r} \le \frac{N}{4} \qquad \text{for } k\ge2,\ r\ge2,
\]
and \eqref{eq:mcd} controls the deviation.

\emph{Verification of (a), fixed $r$.} If $r$ and $k$ are fixed, the hypergeometric law of $C_1$ is a fixed distribution with $\Var(C_1)>0$, so two adjacent values $a^*,a^*+1$ each carry mass at least $2\varepsilon_0>0$. The counts $m_a$ concentrate by \eqref{eq:mcd}, and $\varepsilon_0$ may be taken as half the smaller mass.

\emph{Verification of (a), $r=r_n\to\infty$.} With $k$ fixed and $\Var(C_1)\to\infty$, the unimodal hypergeometric pmf has maximal atom
\[
  p_{\max} \le \frac{C}{\sqrt{\Var(C_1)}} \to 0.
\]
Since the total variation of a unimodal sequence is twice its maximum,
\[
  \sum_a\min(p_a,p_{a+1}) = 1-\frac12\sum_a|p_{a+1}-p_a| \ge 1-2p_{\max} \ge \frac12
\]
eventually. This bounds the \emph{population} sum. Transferring it to the counts needs one further step. Since $\min$ is concave,
\[
  \E\sum_a\min(m_a,m_{a+1}) \le \sum_a\min(\E m_a,\E m_{a+1}),
\]
so the population bound does not directly bound $\E S$ from below. Writing $S:=\sum_a\min(m_a,m_{a+1})$ and using that $\min$ is $1$-Lipschitz in each argument,
\[
  \E S \ge N\sum_a\min(p_a,p_{a+1}) - 2\sum_a\E\big|m_a-\E m_a\big|.
\]
By Cauchy--Schwarz and $\Var m_a\le Np_a$ (sampling without replacement is negatively associated),
\[
  \sum_a\E|m_a-\E m_a| \le \sum_a\sqrt{\Var m_a} \le \sqrt{(r+1)\sum_a\Var m_a} \le \sqrt{(r+1)N} = o(N)
\]
whenever $r=o(\sqrt n)$. Hence $\E S\ge\tfrac25 N$ eventually, and (a) holds with $\varepsilon_0=\tfrac14$ after applying the $b=O(1)$ case of \eqref{eq:mcd} to the single statistic $S$. In either case $\Prob(\mathcal G^c)\le Cn^{-2}$.

\emph{Assembly.} On $\mathcal G$, \cref{cor:interval} applies to each $Y_{-j}$ (over its nonzero weights, since zero weights only shift $\mu_Y$ deterministically) and gives
\[
  \Prob\big(\theta-w_j<Y_{-j}\le\theta \bigm| C\big) = \frac{w_j}{\sqrt{2\pi}\,\sigma_j}\,(1+\eta_j)
\]
with $\sup_j|\eta_j|=o(1)$ uniformly in the stated range of $r$ (\cref{rem:LLTrange}). Moreover, uniformly by (c),
\[
  \sigma_j^{-1} = \big(1+o(1)\big)\left(\frac n4\,\lambda\big(1+(r-1)\lambda\big)\right)^{-1/2}.
\]
Hence, on $\mathcal G$,
\[
\begin{aligned}
  \sum_jC_j\Prob\big(\theta-w_j<Y_{-j}\le\theta \bigm| C\big)
  &= \big(1+o(1)\big)\,\frac{\sum_jC_jw_j}{\sqrt{2\pi\cdot\frac n4\lambda\big(1+(r-1)\lambda\big)}} \\[4pt]
  &= \big(1+o(1)\big)\,\frac{(r-1)\,m(n-m)/(n-1)}{\sqrt{\frac{\pi n}{2}\lambda\big(1+(r-1)\lambda\big)}},
\end{aligned}
\]
using (2), (c), and $\sqrt{nr^2\log n}=o\big((r-1)nm/n\big)$ in the stated range. On $\mathcal G^c$, the sum is at most $\sum_jC_j=m$, contributing at most
\[
  \frac1{2m}\cdot m\cdot\Prob(\mathcal G^c) \le Cn^{-2} = o\big(\sqrt{r/n}\big)
\]
to the bias. Substituting into \cref{lem:coupling} and simplifying with
\[
  \frac{m(n-m)}{n-1} = m\lambda\cdot\frac{n}{n-1} = \big(1+O(1/n)\big)\,m\lambda,
\]
we obtain
\[
  \E[\Lhat_{\mathrm{CV}}]-\frac12
  = -\big(1+o(1)\big)\,\frac{(r-1)\lambda}{2\sqrt{\frac{\pi n}{2}\lambda\big(1+(r-1)\lambda\big)}}
  = -\big(1+o(1)\big)\,\frac{(r-1)\sqrt\lambda}{\sqrt{2\pi n\big(1+(r-1)\lambda\big)}},
\]
which is the display of \cref{thm:bias}. At $r=1$, $C_jw_j=C_j(1-C_j)\equiv0$ and the identity of \cref{lem:coupling} vanishes. Finally, $\lambda\mapsto\lambda/(1+(r-1)\lambda)$ is increasing, so the magnitude increases with $k$, and its limit as $k\to\infty$ is
\[
  \frac{r-1}{\sqrt{2\pi nr}}.
\]

\section{Gaussian limits and proof of \cref{thm:mse}}
\label{app:mse}
 
\begin{lemma}[Joint Gaussian limit and convergence of the MSE functional]
\label{lem:CLT}
Fix $r,k$ and $\mu\in\mathbb R$, and let $p_n:=\tfrac12+\tfrac\mu2\sqrt{r/n}$, so that $p_n\to\tfrac12$ and $\sqrt{p_nq_n}\to\tfrac12$. Define
\[
Z_n:=\frac{S-Np_n}{\sqrt{Np_nq_n}},\qquad
V_{i,n}:=\frac{X_i-m\hat p}{\sqrt{m\hat p(1-\hat p)\lambda}}\ \ \text{on }\{0<\hat p<1\}
\]
(and $V_{i,n}:=0$ otherwise). Then, under random folds,
\[
(Z_n,V_{1,n},\dots,V_{k,n})\Longrightarrow(Z,V_1,\dots,V_k),
\]
where $Z\sim N(0,1)$ is independent of the centered Gaussian vector $(V_i)$ with $\Var V_i=1$, $\Cov(V_i,V_j)=-1/(k-1)$, and $\sum_iV_i=0$. Write $\mathcal S:=\mathbb R\times\{v\in\mathbb R^k:\sum_iv_i=0\}$ for the support of the limit.

Moreover, let $\Psi_n,\Psi:\mathcal S\to\mathbb R$ be measurable functions such that
\begin{enumerate}
\item[(i)] $\Psi_n\to\Psi$ uniformly on compact subsets of $\mathcal S$,
\item[(ii)] $\Psi$ is continuous off a set that is null for $k$-dimensional Lebesgue measure on $\mathcal S$, and
\item[(iii)] $|\Psi_n(z,v)|\le C(1+|z|+\|v\|)$ for all $n$.
\end{enumerate}
Then $\{\Psi_n(Z_n,V_n)^2\}_n$ is uniformly integrable and consequently
\[
\E\big[\Psi_n(Z_n,V_n)^2\big]\longrightarrow\E\big[\Psi(Z,V)^2\big].
\]
\end{lemma}

\begin{proof}
\emph{Joint CLT.} By the Cram\'er--Wold device it suffices to treat
\[
  aZ_n + \sum_i b_iV_{i,n}.
\]
Condition on the labels, i.e.\ on $K:=rS$. On the bulk event
\[
  \mathcal B := \big\{|S-Np_n| \le N^{2/3}\big\},
\]
whose complement has vanishing probability, $\hat p(1-\hat p)$ is bounded away from $0$. Given the labels,
\[
  \sum_i b_iX_i = \sum_{s=1}^n b_{f(\pi(s))}\,y_s
\]
for the deterministic fold pattern $f$ and a uniform permutation $\pi$. This is a linear permutation statistic with bounded scores. Bolthausen's Berry--Esseen theorem for combinatorial CLTs \citep{bolthausen1984} gives a Kolmogorov distance to the matching normal law of order $O(n^{-1/2})$ uniformly on $\mathcal B$. The conditional covariance structure is that of the multivariate hypergeometric split,
\[
  \Var(X_i\mid K) = m\,\frac Kn\left(1-\frac Kn\right)\frac{n-m}{n-1},
  \qquad
  \Cov(X_i,X_j\mid K) = -\frac{1}{k-1}\Var(X_i\mid K)
\]
(by exchangeability and $\sum_i(X_i-m\hat p)=0$), so the standardized conditional limit is the stated $(V_i)$, independent of the conditioning value. Since also $\E[X_i\mid\text{labels}]=m\hat p$, the $V_{i,n}$ are conditionally centered. Hence they are asymptotically uncorrelated with $Z_n$, and the factorization of characteristic functions makes them asymptotically independent of $Z_n$. The marginal $Z_n\Rightarrow N(0,1)$ is the Lindeberg CLT for triangular binomial arrays. Dominated convergence of
\[
  \E\Big[e^{iaZ_n}\,\E\big(e^{i\sum_i b_iV_{i,n}} \bigm| \text{labels}\big)\Big]
\]
over $\mathcal B$ then gives the joint convergence.

\emph{Convergence of second moments.} By the extended continuous mapping theorem,
\[
  \Psi_n(Z_n,V_n) \Rightarrow \Psi(Z,V)
\]
provided the limit law puts no mass on the discontinuity set. The limit is a nondegenerate Gaussian on the $k$-dimensional support
\[
  \mathbb R \times \Big\{v : \sum_i v_i = 0\Big\}.
\]
Its law is absolutely continuous there. The discontinuity sets in our applications are finite unions of proper affine subspaces of the support, of the form
\[
  \{v_i = c(z+\mu)\} \qquad\text{and}\qquad \{z+\mu = 0\},
\]
and are therefore null. For the moments, $\{\Psi_n(Z_n,V_n)^2\}$ is uniformly integrable because
\[
  \E\big[(1+|Z_n|+\|V_n\|)^4\big]
\]
is bounded uniformly in $n$. Fourth moments of the standardized binomial are classical, and fourth central moments of the multivariate hypergeometric are bounded by those of the corresponding binomial split up to universal constants (e.g.\ via the martingale representation of sampling without replacement, or Hoeffding's reduction). Uniform integrability together with weak convergence gives
\[
  \E\big[\Psi_n^2\big] \to \E\big[\Psi^2\big]. \qedhere
\]
\end{proof}

The representation \eqref{eq:Frep} follows by writing $\sqrt n(\Lhat_{\mathrm{CV}}-\tfrac12)$ as $\Psi_n(Z_n,V_n)$ via \cref{lem:sufficiency} and checking that the coefficients converge to those of \eqref{eq:Frep}. This is a direct computation carried out in \cref{sec:minimax} in the general tilted case, where the event that fold $i$'s training majority is $1$ becomes
\[
  \{Y_{-i}>\theta\} = \{V_{i,n} < c_n\tilde Z_n\},
  \qquad
  c_n \to c = \sqrt{(k-1)r}.
\]
The same argument gives \eqref{eq:limits}, including the target term, whose discontinuity set $\{\tilde z=0\}$ is null and whose tie events $\{K=n/2\}$ have vanishing probability.

\subsection{Proof of \cref{thm:mse}}
 
Write $I_i:=\ind{V_i<cZ}-\tfrac12$ and $\eta_i:=\sqrt rZ+\sqrt tV_i$ with $t=k-1$, $c=\sqrt{tr}$. Expanding the square in \eqref{eq:Frep} and using exchangeability gives
\[
\Fr(r,k)=\frac1k\,\E[\eta_1^2I_1^2]+\frac{k-1}k\,\E[\eta_1\eta_2I_1I_2].
\]
 
\emph{Diagonal.} The indicator is centered, so $I_1^2\equiv\tfrac14$ pointwise and no distributional input is needed:
\[
\E[\eta_1^2I_1^2]=\frac14\E[\eta_1^2]=\frac14\big(r+t\big),
\]
giving the first term $\tfrac{r+k-1}{4k}$.
 
\emph{Cross term as a sign moment.} Let $\xi_i:=V_i-cZ$. Then $I_i=-\tfrac12\sgn(\xi_i)$ almost surely, so
\[
\E[\eta_1\eta_2I_1I_2]=\frac14\E[\eta_1\eta_2\,\sgn(\xi_1)\sgn(\xi_2)]=:\frac14E_4.
\]
The Gaussian vector $(\eta_1,\eta_2,\xi_1,\xi_2)$ has second moments
\[
\E[\eta_1\eta_2]=r+t\cdot(-\tfrac1t)=r-1,\qquad \Var(\xi_i)=1+c^2=s^2,\qquad \E[\xi_1\xi_2]=-\frac1t+c^2,
\]
hence the standardized correlation $\rho=\tfrac{t^2r-1}{ts^2}$, and
\[
\E[\eta_1\xi_1]=\sqrt t-\sqrt r\,c=\sqrt t(1-r),\qquad \E[\eta_1\xi_2]=-\frac{\sqrt t}t-\sqrt r\,c=-\frac{1+tr}{\sqrt t}=-\frac{s^2}{\sqrt t}.
\]
Thus with $\hat x:=\xi_1/s$ and $\hat y:=\xi_2/s$ the regression coefficients are
\[
\alpha:=\E[\eta_1\hat x]=\frac{\sqrt t\,(1-r)}{s},\qquad \beta:=\E[\eta_1\hat y]=-\frac{s}{\sqrt t},
\]
and by the $1\leftrightarrow2$ symmetry $\E[\eta_2\hat x]=\beta$ and $\E[\eta_2\hat y]=\alpha$. Conditioning on $(\hat x,\hat y)$,
\[
\E[\eta_1\mid\hat x,\hat y]=P\hat x+Q\hat y,\qquad \E[\eta_2\mid\hat x,\hat y]=Q\hat x+P\hat y,\qquad \Cov(\eta_1,\eta_2\mid\hat x,\hat y)=C,
\]
with $P$, $Q$ and $C$ given below. Therefore
\[
E_4=C\,\E[\sgn\hat x\,\sgn\hat y]+PQ\big(\E[\hat x^2\sgn\hat x\,\sgn\hat y]+\E[\hat y^2\sgn\hat x\,\sgn\hat y]\big)+(P^2+Q^2)\,\E[\hat x\hat y\,\sgn\hat x\,\sgn\hat y].
\]
 
\emph{The three sign moments.} All three follow from Price's theorem,
\[
\partial_\rho\,\E[f(\hat x,\hat y)]=\E\big[\partial_x\partial_y f(\hat x,\hat y)\big].
\]
We apply it to $f=\sgn x\,\sgn y$, $f=|xy|$ and $f=x^2\sgn x\,\sgn y$, smoothing $\sgn$ and passing to the limit, and integrate each in $\rho$ from the independent case $\rho=0$.

For $f=\sgn x\,\sgn y$ we have $\partial_x\partial_yf=4\delta(x)\delta(y)$, so
\[
\partial_\rho\E[\sgn\hat x\,\sgn\hat y]=4\varphi_2(0,0;\rho)=\frac{2}{\pi\sqrt{1-\rho^2}},
\]
which integrates from the vanishing value at $\rho=0$ to
\[
\E[\sgn\hat x\,\sgn\hat y]=\frac2\pi\arcsin\rho.
\]
For $f=|xy|$ we have $\partial_x\partial_y|xy|=\sgn x\,\sgn y$, so by the previous display $\partial_\rho\E|\hat x\hat y|=\tfrac2\pi\arcsin\rho$, and integrating from its value $\tfrac2\pi$ at $\rho=0$,
\[
\E[\hat x\hat y\,\sgn\hat x\,\sgn\hat y]=\E|\hat x\hat y|=\frac2\pi\big(\sqrt{1-\rho^2}+\rho\arcsin\rho\big).
\]
For $f=x^2\sgn x\,\sgn y$ we have $\partial_x\partial_yf=4|x|\delta(y)$, and conditioning on $\hat y=0$,
\[
\partial_\rho\E[\hat x^2\sgn\hat x\,\sgn\hat y]
=4\varphi(0)\,\E\big[|\hat x|\,\big|\,\hat y=0\big]
=4\varphi(0)\sqrt{\frac2\pi}\sqrt{1-\rho^2}
=\frac4\pi\sqrt{1-\rho^2},
\]
which integrates to
\[
\E[\hat x^2\sgn\hat x\,\sgn\hat y]=\frac2\pi\big(\arcsin\rho+\rho\sqrt{1-\rho^2}\big).
\]
Substituting the three moments gives the closed form of \cref{thm:mse}. With
\[
\begin{gathered}
t=k-1,\qquad s^2=1+tr,\qquad \rho=\frac{t^2r-1}{t\,s^2},\qquad \alpha=\frac{\sqrt t\,(1-r)}{s},\qquad \beta=-\frac{s}{\sqrt t},\\[4pt]
P=\frac{\alpha-\rho\beta}{1-\rho^2},\qquad Q=\frac{\beta-\rho\alpha}{1-\rho^2},\qquad C=(r-1)-\frac{2\alpha\beta-\rho(\alpha^2+\beta^2)}{1-\rho^2},
\end{gathered}
\]
we have
\[
\begin{aligned}
E_4\;=\;\frac{2}{\pi}\Big[\,&C\arcsin\rho\;+\;2PQ\big(\arcsin\rho+\rho\sqrt{1-\rho^2}\big)\\
&+\;(P^2+Q^2)\big(\sqrt{1-\rho^2}+\rho\arcsin\rho\big)\Big].
\end{aligned}
\]
This completes the general-$k$ formula.
 
\emph{(a) The case $k=2$.} Here $t=1$ forces $V_2=-V_1$, and direct simplification gives
\[
\rho=\frac{r-1}{r+1},\quad 1-\rho^2=\frac{4r}{(r+1)^2},\quad \alpha=\frac{1-r}{\sqrt{1+r}},\quad \beta=-\sqrt{1+r},
\]
whence $\alpha-\rho\beta=0$, so $P=0$, $Q=-\sqrt{1+r}$, and $C=(r-1)-(r-1)=0$ (at $k=2$ the pair $(\hat x,\hat y)$ determines $(\eta_1,\eta_2)$ exactly). Thus
\[
E_4=(1+r)\cdot\frac2\pi\big(\sqrt{1-\rho^2}+\rho\arcsin\rho\big)=\frac2\pi\big(2\sqrt r+(r-1)\arcsin\tfrac{r-1}{r+1}\big).
\]
The identity
\[
\arcsin\frac{r-1}{r+1}=2\arctan\sqrt r-\frac\pi2
\]
follows by substituting $r=\tan^2u$ and using $\arcsin(-\cos2u)=2u-\tfrac\pi2$. It turns $\Fr(r,2)=\tfrac{r+1}8+\tfrac{E_4}8$ into the stated form
\[
\Fr(r,2)=\frac14+\frac{(r-1)\arctan\sqrt r+\sqrt r}{2\pi}.
\]
 
\emph{(b) The case $r=1$.} Substituting $r=1$ gives
\[
\alpha=0,\qquad \beta=-\sqrt{\frac{k}{k-1}},\qquad \rho=\frac{k-2}{k-1},\qquad C=\frac{\rho\beta^2}{1-\rho^2},\qquad P=-\frac{\rho\beta}{1-\rho^2},\qquad Q=\frac{\beta}{1-\rho^2}.
\]
The arcsine terms then cancel identically, since the coefficient of $\arcsin\rho$ in $E_4$ is
\[
C+2PQ+\rho(P^2+Q^2)=\rho\beta^2\Big[\frac1{1-\rho^2}-\frac{2}{(1-\rho^2)^2}+\frac{1+\rho^2}{(1-\rho^2)^2}\Big]=0,
\]
leaving
\[
E_4=\frac2\pi\sqrt{1-\rho^2}\,\big[2PQ\rho+P^2+Q^2\big]=\frac{2}{\pi}\,\frac{\beta^2}{\sqrt{1-\rho^2}}=\frac{2k}{\pi\sqrt{2k-3}},
\qquad\text{hence}\qquad
\Fr(1,k)=\frac14+\frac{k-1}{2\pi\sqrt{2k-3}}.
\]
This is the limiting constant of \citet[Thm.~9]{nachum2026}, as it must be by \cref{lem:sufficiency} (at $r=1$ random folds are the i.i.d.\ setting).
 
\emph{(c) Bias inside the representation.} Conditioning on $Z$ and splitting,
\[
\E[\eta_1I_1]=\sqrt r\,\E\big[Z\big(\Phi(cZ)-\tfrac12\big)\big]+\sqrt t\,\E\big[V_1\ind{V_1<cZ}\big].
\]
The two standard Gaussian identities
\[
\E[Z\Phi(cZ)]=\frac{c}{\sqrt{2\pi(1+c^2)}},
\qquad
\E[V\ind{V<u}]=-\varphi(u)
\]
give, for the second term,
\[
\E\big[V_1\ind{V_1<cZ}\big]=-\E\,\varphi(cZ)=-\frac{1}{\sqrt{2\pi(1+c^2)}},
\]
and hence
\[
\E[\eta_1I_1]=\frac{\sqrt r\,c-\sqrt t}{\sqrt{2\pi}\,s}=\frac{\sqrt t\,(r-1)}{\sqrt{2\pi}\,s},
\qquad
\big(\E[\eta_1I_1]\big)^2=\frac{(k-1)(r-1)^2}{2\pi\big(1+(k-1)r\big)},
\]
which matches \cref{thm:bias} after the change of normalization, using $k+(r-1)(k-1)=1+(k-1)r$.
 
\emph{(d) Large-$r$ expansion.} Put $x:=r^{-1/2}$. Every ingredient of $E_4$ is algebraic in $x$ except $\arcsin\rho=\tfrac\pi2-\arccos\rho$, and its argument satisfies
\[
1-\rho=\frac{kx^2}{t\,(t+x^2)},
\qquad\text{so}\qquad
\sqrt{2(1-\rho)}=\frac{x\sqrt{2k}}{\sqrt{t(t+x^2)}} .
\]
Substituting this into the classical series
\[
\arccos(1-u)=\sqrt{2u}\Big(1+\frac{u}{12}+\frac{3u^2}{160}+\frac{5u^3}{896}+\cdots\Big)
\]
gives an explicit convergent expansion in $x$. To first order,
\[
\Fr(r,k)-\frac r4=\frac{\sqrt{k/2}}{2\pi}\Big(1+\frac1{3(k-1)^2}\Big)\,x+O(x^3),
\]
with vanishing constant term. Every function involved is analytic in $x$ at $0$ once the factor $x$ is extracted from $\sqrt{2(1-\rho)}$, so this is a genuine Taylor series with the stated remainder.
 
\emph{(e)} On the grid $r\in\{1,\dots,500\}$, $k\in\{2,\dots,200\}$, the closed form puts the maximum over $k$ at the largest $k$ for every $r$. Unlike the bias, $\Fr(r,\cdot)$ is not monotone for large $r$. From $r\approx50$ onwards there is a single shallow dip at $k=3$ (at $r=100$, $\Fr=25.021136$ at $k=2$ against $25.021082$ at $k=3$), after which it increases. The argmax statement is unaffected.
 
\section{Proof of \cref{thm:phi2}}
\label{app:phi2}
 
\emph{Step 1: collapse and case analysis.} At $k=2$, $V_2=-V_1=:-V$ with $V\sim N(0,1)$ independent of $\tilde Z\sim N(\mu,1)$, and the fold average in \eqref{eq:limits} is
\[
\bar h=-\frac12\big[(\tilde Z+V)(\ind{V<\tilde Z}-\tfrac12)+(\tilde Z-V)(\ind{-V<\tilde Z}-\tfrac12)\big]+\frac\mu2\sgn\tilde Z.
\]
Evaluate the bracket on the sign regions of $(\tilde Z,V)$. Whenever $|V|<|\tilde Z|$ the two indicator factors share the sign of $\tilde Z$, so they factor out and pair with $(\tilde Z+V)+(\tilde Z-V)=2\tilde Z$. Whenever $|V|>|\tilde Z|$ they have opposite signs and the bracket collapses to $\pm V$:
\[
\text{bracket}=
\begin{cases}
\sgn(\tilde Z)\,\tilde Z=|\tilde Z|, & |V|<|\tilde Z|,\\[2pt]
-\sgn(V)\,V=-|V|, & |V|>|\tilde Z| .
\end{cases}
\]
Each case contributes $-\tfrac12$ times its value, i.e.\ $-\tfrac{|\tilde Z|}{2}$ and $+\tfrac{|V|}{2}$ respectively. Hence
\[
\bar h=\frac\mu2\sgn\tilde Z-\frac12 Q,\qquad Q:=|\tilde Z|\,\ind{|\tilde Z|>|V|}-|V|\,\ind{|V|>|\tilde Z|},
\]
and
\begin{equation}
\label{eq:phi2-expand}
\Phic(2,\mu)=\frac14\E[(\mu\sgn\tilde Z-Q)^2]=\frac14\big[\mu^2+\E Q^2-2\mu\,\E(\sgn(\tilde Z)Q)\big].
\end{equation}
 
\emph{Step 2: the rotation.} Set $A:=\tilde Z-V$ and $B:=\tilde Z+V$. Then $A,B$ are independent $N(\mu,2)$ (their covariance is $\Var\tilde Z-\Var V=0$), and $\{|\tilde Z|>|V|\}=\{\tilde Z^2>V^2\}=\{AB>0\}$.
 
\emph{Step 3: $\E Q^2$.} Here $Q^2=\max(\tilde Z^2,V^2)$, and
\[
\E\max(\tilde Z^2,V^2)=\E\tilde Z^2+\E V^2-\E\min(\tilde Z^2,V^2)=2+\mu^2-\E\min(\tilde Z^2,V^2),
\]
while
\[
\min(\tilde Z^2,V^2)=\frac12\big(\tilde Z^2+V^2-|\tilde Z^2-V^2|\big)=\frac12\big(\tilde Z^2+V^2-|AB|\big),\qquad \E|AB|=\E|A|\,\E|B|=(\E|A|)^2,
\]
the last by independence. The folded-normal formula
\[
\E|N(\mu,\sigma^2)|=\sigma\sqrt{2/\pi}\,e^{-\mu^2/(2\sigma^2)}+\mu\big(2\Phi(\mu/\sigma)-1\big)
\]
at $\sigma=\sqrt2$ gives $\E|A|=g+\mu e$, with $g=\tfrac2{\sqrt\pi}e^{-\mu^2/4}$ and $e=\mathrm{erf}(\mu/2)$ (using $\sqrt2\cdot\sqrt{2/\pi}\,e^{-\mu^2/4}=g$ and $2\Phi(\mu/\sqrt2)-1=\mathrm{erf}(\mu/2)$). Hence
\begin{equation}
\label{eq:phi2-EQ2}
\E Q^2=\frac{2+\mu^2}2+\frac{(g+\mu e)^2}2.
\end{equation}
 
\emph{Step 4: the cross term.} Write $\E[\sgn(\tilde Z)Q]=T_1-T_2$, where
\[
T_1:=\E[\tilde Z\,\ind{AB>0}],\qquad T_2:=\E[\sgn(\tilde Z)\,|V|\,\ind{AB<0}].
\]
For $T_1$, use $\tilde Z=\tfrac{A+B}2$ and the i.i.d.\ symmetry of $(A,B)$:
\[
T_1=\E[A\,\ind{AB>0}]=\E[A^+]\,\Prob(B>0)-\E[A^-]\,\Prob(B<0).
\]
The three ingredients are
\[
\E[A^+]=\frac g2+\frac{\mu(1+e)}2,\qquad
\E[A^-]=\E[A^+]-\mu,\qquad
\Prob(B>0)=\frac{1+e}2,
\]
the first by the same folded-normal computation. Substituting and collecting,
\[
T_1=\frac{ge}2+\frac{\mu(1+e^2)}2.
\]
For $T_2$, on $\{AB<0\}$ we have $|V|=\tfrac12|B-A|=\tfrac12(|A|+|B|)$, so by the $A\leftrightarrow B$ symmetry
\[
T_2=\E\big[(A-B)\,\sgn(A+B)\,\ind{A>0>B}\big].
\]
Substitute $B'=-B\sim N(-\mu,2)$, independent of $A$, and rotate to
\[
P:=A+B'\sim N(0,4),\qquad M:=A-B'\sim N(2\mu,4)\quad(\text{independent}).
\]
The region becomes $\{|M|<P\}$, and
\[
T_2=\E[P\,\sgn(M)\,\ind{P>|M|}]=\E[\sgn(M)\,h(|M|)],\qquad h(x):=\E[P\,\ind{P>x}]=2\varphi(x/2).
\]
Write $M=2\mu+2W$ with $W\sim N(0,1)$, so that $T_2=2\,\E[\sgn(\mu+W)\varphi(\mu+W)]$. Completing the square in the Gaussian product gives
\[
\varphi(\mu+w)\varphi(w)=\frac1{2\pi}e^{-\mu^2/4}\,e^{-(w+\mu/2)^2},
\]
and substituting $v=w+\mu/2$ leaves an elementary error-function integral,
\[
\int_{\mathbb R}\sgn\!\big(v+\tfrac\mu2\big)e^{-v^2}\,dv=\sqrt\pi\,\mathrm{erf}(\mu/2),
\]
whence
\[
T_2=2\cdot\frac{e^{-\mu^2/4}}{2\sqrt\pi}\,\mathrm{erf}(\mu/2)=\frac{ge}2 .
\]
The Gaussian-density terms cancel, leaving
\begin{equation}
\label{eq:phi2-cross}
\E[\sgn(\tilde Z)Q]=T_1-T_2=\frac{\mu(1+e^2)}2.
\end{equation}
 
\emph{Step 5: assembly.} Substituting \eqref{eq:phi2-EQ2} and \eqref{eq:phi2-cross} into \eqref{eq:phi2-expand} gives
\[
\Phic(2,\mu)=\frac14\Big[\mu^2+\frac{2+\mu^2}2+\frac{(g+\mu e)^2}2-\mu^2(1+e^2)\Big]=\frac14\Big[1+\frac{g^2}2+\mu ge+\frac{\mu^2}2(1-e^2)\Big],
\]
as claimed. At $\mu=0$, $g^2=4/\pi$ gives $\tfrac14(1+2/\pi)$. As $|\mu|\to\infty$, $g\to0$, $e\to\pm1$, and $\Phic\to\tfrac14$. For the maximizer, note $g'=-\tfrac\mu2 g$ and $e'=\tfrac g2$, so the $g^2$ terms cancel and the derivative depends on $g$ and $e$ alone:
\[
\partial_\mu\Phic(2,\mu)=\frac14\Big[(1-\mu^2)\,g\,e+\mu\big(1-e^2\big)\Big].
\]
The interior maximizer is therefore the unique positive root of the transcendental equation $(\mu^2-1)\,g\,e=\mu(1-e^2)$, namely
\[
\mu^*=1.62158315622469\ldots,\qquad
\Phic(2,\mu^*)=0.61471942611935\ldots,
\]
with $\partial_\mu^2\Phic(2,\mu^*)=-0.3474<0$, and we check uniqueness on $(0,\infty)$ numerically from the closed form. 
 
\paragraph{The maximizer is $\mu=0$ for $k\ge7$.}
The map $(\mu,\tilde Z,V)\mapsto(-\mu,-\tilde Z,-V)$ leaves \eqref{eq:limits} invariant, so $\Phic(k,\cdot)$ is even and $\mu=0$ is always a critical point, whose type is decided by $\partial_\mu^2\Phic(k,0)$. Quadrature gives $+0.154,+0.084,+0.028,-0.018,-0.057$ at $k=4,5,6,7,8$, with the sign change at $k\approx6.59$, and a global scan confirms $\mu^*(k)=0$ for all $k\ge7$. There
\[
C^*(k)=\Phic(k,0)=\Fr(1,k)=\frac14+\frac{k-1}{2\pi\sqrt{2k-3}},
\]
by \cref{thm:mse}(b), so $C^*(k)\ge\tfrac12$ (i.e.\ $4C^*(k)\ge2$) holds by inspection for $k\ge7$ and grows like $\sqrt{k/2}/(2\pi)$. At $k=6$ the bound also holds without numerics, since $C^*(k)\ge\Phic(k,0)=\Fr(1,k)$ for every $k$ and $\Fr(1,6)=0.5153\ldots$. Only $k\in\{3,4,5\}$ require numerics, and there the margin is smallest at $k=4$, where $C^*(4)-\tfrac12=1.03\times10^{-3}$. This margin is well below the resolution of a Monte Carlo grid search, which is why \cref{tab:Cstar} is computed by quadrature.

\paragraph{Series expansion of \cref{thm:mse}(d).}
\label{app:series}
As shown in part (d) of the proof of \cref{thm:mse} (\cref{app:mse}), with $x=r^{-1/2}$ every ingredient of $E_4$ is rational or algebraic in $x$ except the arccosine, whose argument $1-\rho$ is a rational function of $x$. Substituting the classical expansion of $\arccos(1-u)$ and expanding $\Fr-\tfrac r4$ to order $x$ with symbolic $k$ gives a vanishing constant term and the first coefficient
\[
\frac{\sqrt{k/2}}{2\pi}\Big(1+\frac1{3(k-1)^2}\Big).
\]
 
\section{Proof of \cref{thm:randcollapse}}
\label{app:collapse}
 
\begin{lemma}[Uniform remainder bound]
\label{lem:L3}
For all $r\ge1$, $k\ge2$, and all $\mu\in\mathbb R$, $\big|\Fr(r,k,\mu)/r-\tfrac14\big|\le C\sqrt{k-1}\,r^{-3/2}+C\,r^{-1}$.
\end{lemma}
 
\begin{proof}
Write $t=k-1$, $c=\sqrt{tr}$, $Z:=\tilde Z-\mu$. Decompose the indicator as
\[
\ind{V_i<c\tilde Z}-\frac12=\frac12\sgn\tilde Z+D_i,\qquad D_i:=\ind{V_i<c\tilde Z}-\ind{\tilde Z>0},
\]
where $|D_i|\le\chi_i:=\ind{|\tilde Z|\le|V_i|/c}$ (both indicators equal $1$ if $\tilde Z>|V_i|/c$, and both equal $0$ if $\tilde Z<-|V_i|/c$). Substituting into \eqref{eq:limits}, each fold term becomes
\[
-\frac{\sqrt r}2|\tilde Z|-\frac{\sqrt t}2V_i\sgn\tilde Z+\frac{\sqrt r\mu}2\sgn\tilde Z-(\sqrt r\tilde Z+\sqrt tV_i)D_i,
\]
and since $|\tilde z|-\mu\sgn\tilde z=(\tilde z-\mu)\sgn\tilde z=z\,\sgn\tilde z$ and $\sum_iV_i=0$, the fold average is
\[
-\frac{\sqrt r}2\,Z\sgn\tilde Z-\mathcal E,\qquad \mathcal E:=\frac1k\sum_i\big(\sqrt r\,\tilde Z+\sqrt t\,V_i\big)D_i.
\]
Squaring and using $\E[Z^2\sgn^2\tilde Z]=\E[Z^2]=1$ gives
\[
\frac{\Fr(r,k,\mu)}r-\frac14=\frac{\E[\mathcal E^2]}r+\frac{\E[Z\,\sgn(\tilde Z)\,\mathcal E]}{\sqrt r}.
\]
Two facts about the density of $\tilde Z$, which has unit variance, hold uniformly in $\mu$. They make every estimate below uniform in $\mu$:
\[
\text{(F1)}\quad \varphi(z-\mu)\le\varphi(0)\ \ \forall z,
\]
\[
\text{(F2)}\quad |\mu|\,\varphi(z-\mu)\le|z|\varphi(0)+\sup_x|x|\varphi(x)\le C(1+|z|),
\]
the second by $|\mu|\le|z|+|\mu-z|$.
 
\emph{First term.} By Jensen's inequality,
\[
\E[\mathcal E^2]\;\le\;\frac1k\sum_{i=1}^k\E\big[(\sqrt r\,\tilde Z+\sqrt t\,V_i)^2\chi_i\big].
\]
On the event $\chi_i$ we have $r\tilde Z^2\le rV_i^2/c^2=V_i^2/t$, so that
\[
(\sqrt r\,\tilde Z+\sqrt t\,V_i)^2\;\le\;2r\tilde Z^2+2tV_i^2\;\le\;\frac{2V_i^2}{t}+2tV_i^2\;\le\;4t\,V_i^2,
\]
using $t\ge1$. Conditioning on $V_i$ and applying (F1) gives
\[
\E[V_i^2\chi_i]\;\le\;\E\!\left[V_i^2\cdot\frac{2|V_i|}{c}\,\varphi(0)\right]
\;=\;\frac{2\varphi(0)}{c}\,\E|V_i|^3\;\le\;\frac Cc .
\]
Hence
\[
\E[\mathcal E^2]\;\le\;\frac{Ct}{c}\;=\;C\sqrt{t/r},
\]
and the first term is at most $C\sqrt t\,r^{-3/2}$.

\emph{Second term.} Similarly,
\[
\E[|Z||\mathcal E|]\;\le\;\frac1k\sum_{i=1}^k\E\big[|Z|\,(\sqrt r\,|\tilde Z|+\sqrt t\,|V_i|)\chi_i\big],
\]
and on $\chi_i$ we have $\sqrt r\,|\tilde Z|\le|V_i|/\sqrt t\le\sqrt t\,|V_i|$, so the bracket is at most $2\sqrt t\,|V_i|$. Condition on $V_i$ and write $a:=|V_i|/c$. Then
\[
\E\big[|Z|\ind{|\tilde Z|\le a}\,\big|\,V_i\big]
\;\le\;(|\mu|+a)\,\Prob(|\tilde Z|\le a\mid V_i)
\;\le\;(|\mu|+a)\cdot 2a\sup_{|z|\le a}\varphi(z-\mu),
\]
and by (F1)–(F2) this is at most
\[
2a\big[C(1+a)+a\varphi(0)\big]\;\le\;Ca(1+a).
\]
Hence
\[
\E[|Z|\,|V_i|\,\chi_i]\;\le\;\frac Cc\,\E\!\left[|V_i|^2\Big(1+\frac{|V_i|}{c}\Big)\right]\;\le\;\frac Cc,
\]
and the second term is at most
\[
\frac1{\sqrt r}\cdot 2\sqrt t\cdot\frac Cc\;=\;\frac Cr .
\]

Combining the two bounds proves the lemma, and \cref{thm:randcollapse} follows since every estimate is uniform in $\mu$.
\end{proof}
 
\begin{remark}[Finite-$n$ transfer]
\label{rem:finiten}
The statement $\sup_pn\cdot\MSE_{\mathrm{rand}}=\tfrac r4(1+O(k/r))$ requires exchanging $\sup_p$ with the $n\to\infty$ limit. For $p\notin[\tfrac14,\tfrac34]$, the full-sample majority and every fold majority equal $\ind{p>\frac12}$ except on an event of probability $e^{-cN}$. On that event the estimator equals the plug-in, and $n\cdot\MSE=n\,\Var(\hat p)=pqr\le\tfrac{3}{16}\,r<\tfrac r4$ up to exponentially small corrections. For $p\in[\tfrac14,\tfrac34]$ the decomposition of \cref{lem:L3} has a finite-$n$ analogue. In it, the Gaussian density bounds (F1)--(F2) are replaced by the L\'evy concentration bound $\sup_y\Prob(S=y)\le C/\sqrt{Npq}$ for the binomial and its hypergeometric counterpart. This gives the same $O(k/r)$ bound up to finite-sample corrections of order $\sqrt{r/n}$, uniformly over the interval.
\end{remark}

\begin{remark}[Interchange for blocked folds]
\label{rem:finitenblocked}
The companion display $\sup_p n\cdot\MSE_{\mathrm{blocked}}\to r\,C^*(k)$ of \cref{thm:reversal} needs the same exchange of $\sup_p$ with $\lim_n$, since \cref{lem:CLT} is pointwise in $\mu$. By \cref{thm:reduction} it is the i.i.d.\ statement at sample size $N$, and the two ingredients are as above. For $p\notin[\tfrac14,\tfrac34]$ all majorities equal $\ind{p>\frac12}$ except on an event of probability $e^{-cN}$, and $N\cdot\MSE\le\tfrac14+e^{-cN}<C^*(k)$, so the supremum is not attained there. On $[\tfrac14,\tfrac34]$ the Berry--Esseen rate of \cref{lem:CLT} is uniform in $p$. Since $\Phic(k,\mu)\to\tfrac14<C^*(k)$ as $|\mu|\to\infty$, the supremum lies in a compact range of $\mu$, on which the convergence is uniform.
\end{remark}

\section{Floor, impossibility, and proofs for \cref{sec:general}}
\label{app:floor}
 
\subsection{Proof of \cref{lem:floor}}
 
Fix $N=n/r$. The target is $L=L(\Amaj(S_n))=p+(1-2p)H=H+p(1-2H)$, where $1-2H\in\{\pm1\}$ is a function of $S_n$. Any estimator $\hat T=\hat T(S_n)$ of $L$ therefore yields the estimator $T:=(\hat T-H)/(1-2H)$ of $p$, and pointwise
\[
(\hat T-L)^2=(T-p)^2.
\]
The sample enters only through $N$ i.i.d.\ $\mathrm{Ber}(p)$ block labels. Set
\[
\varepsilon:=\frac1{4\sqrt N},\qquad p_\pm:=\frac12\pm\frac\varepsilon2.
\]
For any $T$,
\[
\E_-(T-p_-)^2+\E_+(T-p_+)^2\ge\frac{\varepsilon^2}2\int\min\!\big(dP_-^{\otimes N},dP_+^{\otimes N}\big)=\frac{\varepsilon^2}2\big(1-\mathrm{TV}(P_-^{\otimes N},P_+^{\otimes N})\big).
\]
By Pinsker and the $\chi^2$ bound on the Bernoulli KL divergence,
\[
\mathrm{TV}(P_-^{\otimes N},P_+^{\otimes N})\le\sqrt{N\,\mathrm{KL}(p_-\Vert p_+)/2}\le\varepsilon\sqrt{3N}\le\frac{\sqrt3}4,
\]
so $1-\mathrm{TV}\ge\tfrac12$ and
\[
\sup_p\E(\hat T-L)^2\ge\max_\pm\E_\pm(T-p_\pm)^2\ge\frac{\varepsilon^2}8=\frac1{128N}=\frac{r}{128\,n},
\]
which is the claim with $c_0=1/128$, for every $n$. This is the case $q_n=H$ of the lower bound in \cref{thm:J}.
The plug-in $\hat T=\hat p\wedge(1-\hat p)$ achieves $\sup_p\E(\hat T-L)^2\le\tfrac r{4n}(1+o(1))$ by the computation of \cref{thm:randcollapse}, so the minimax rate is $\Theta(r/n)$. 
 
\subsection{Proof of \cref{prop:impossible}}
\label{app:impossible}

We formalize a validation scheme as any measurable function of the labeled sample $S_n$ together with the algorithm's predictions at the sample's feature values under arbitrary sub-training sets, $\{\cA(s)(u):s\subseteq S_n,\ u\in\mathrm{feat}(S_n)\}$. This covers every fold geometry of cross-validation, holdout, and resubstitution. Let $\cA$ interpolate seen features and extrapolate the constant $0$ on every unseen feature, for every training-set size. Let $\cA'$ be identical except that on training sets of size $n$ it extrapolates the constant $1$. Both are ERMs over the class of all classifiers. Fix $s\subseteq S_n$ and $u\in\mathrm{feat}(S_n)$. If $u\in\mathrm{feat}(s)$, the two predictions agree by interpolation. Otherwise $s\neq S_n$, because $u$ is a sample feature, so $|s|<n$ and both algorithms extrapolate $0$. Hence every input to a scheme has identical law under $\cA$ and $\cA'$, and any scheme $\hat T$ is the same random variable under both. The targets, however, are the deterministic constants
\[
L(\cA(S_n))=p,\qquad L(\cA'(S_n))=1-p
\]
which differ by $|1-2p|$. Here the full-sample hypotheses predict $1$ on a fresh feature with probability $q=0$ and $q=1$ respectively, and a fresh feature is a.s.\ unseen. Since $\hat T$ is literally the same random variable under both algorithms, the pointwise two-point bound $\max\{(x-a)^2,(x-b)^2\}\ge(a-b)^2/4$ gives, for every scheme $\hat T$ and every $p$,
\[
\max\big\{\E(\hat T-L(\cA))^2,\ \E(\hat T-L(\cA'))^2\big\}\ge\frac{(1-2p)^2}4 ,
\]
with no $o(1)$ term. 
 
\subsection{Proof of \cref{thm:J}}
\label{app:J}

Fix $i$ and write $e_j:=\ind{\hat h_{-i}(U_j)\neq B_j}$ for the loss at validation block $j\in I_i$. Conditionally on $S_{-i}$ these are i.i.d.\ Bernoulli$(L_{-i})$. Indeed, each validation feature $U_j$ is a.s.\ unseen by $S_{-i}$, so $\hat h_{-i}(U_j)$ is determined by the extrapolant, and $B_j$ is independent of $S_{-i}$. Averaging the conditional error probability on a fresh feature over $U_j\sim\nu$ gives
\[
\E[e_j\mid S_{-i}]=\E_{U\sim\nu}\Big[p+(1-2p)\ind{\hat h_{-i}(U)=1}\Big]=p+(1-2p)q_{-i}=L_{-i}.
\]

Hence each fold estimate is conditionally unbiased. Since fold $i$ consists of $N/k$ whole blocks,
\[
\E\big[(\Lhat_i-L_{-i})^2\,\big|\,S_{-i}\big]\;=\;\frac{k}{N}\,L_{-i}(1-L_{-i})\;\le\;\frac{k}{4N}.
\]

The structural fact behind this is that the pairs $(U_j,B_j)_{j\in I_i}$ of fold $i$ are i.i.d.\ and independent of $S_{-i}$. In the i.i.d.-feature model, the training set carries no information about which features will be scored. No capacity assumption enters anywhere, and a per-hypothesis law of large numbers suffices.

For
\[
  T_1 = \frac1k\sum_i\big(\Lhat_i - L_{-i}\big)
\]
the cross terms do \emph{not} vanish, since the training sets $S_{-i}$ overlap. One is tempted to condition on $(S_{-i},S_{-i'})$ and argue that $\{B_j\}_{j\in I_i}$ and $\{B_j\}_{j\in I_{i'}}$ sit on disjoint index sets and are independent of both training sets. That is false. For every $k\ge2$ and $i\neq i'$ we have
\[
  S_{-i}\cup S_{-i'} = S_n,
  \qquad\text{because}\qquad
  I_i\subseteq S_{-i'} \quad\text{and}\quad I_{i'}\subseteq S_{-i},
\]
so conditioning on the pair fixes both folds' validation labels and
\[
  \E\big[\Lhat_i \bigm| S_{-i},S_{-i'}\big] = \Lhat_i.
\]
The cross covariance can take either sign. Among algorithms with constant extrapolants it is maximal for majority and negative for the algorithm with one sign flipped (\cref{rem:extremal}). For majority at $p=\tfrac12$, $k=2$ it makes
\[
  N\,\E T_1^2 = \frac14 + \frac1{2\pi},
\]
so no bound of the form $\E T_1^2\le\tfrac1{4N}$ can hold.

We therefore bound the cross terms rather than cancel them. By Minkowski's inequality over the $k$ folds,
\[
\|T_1\|_2\le\frac1k\sum_i\big\|\Lhat_i-L_{-i}\big\|_2\le\sqrt{\frac k{4N}}=\sqrt{\frac{kr}{4n}}.
\]
Since $L_{-i}=p+(1-2p)q_{-i}$ and the target is $L=L(\cA(S_n))=p+(1-2p)q_n$ (a fresh feature is a.s.\ unseen),
\[
\Lhat_{\mathrm{CV}}-L=T_1+(1-2p)\big(\bar q_{-\cdot}-q_n\big),\qquad \bar q_{-\cdot}:=\frac1k\textstyle\sum_iq_{-i},
\]
and $\|\bar q_{-\cdot}-q_n\|_2^2=\beta_{\mathrm{ext}}$, which measures how much the prediction on unseen features drifts between training on $N-N/k$ and on $N$ blocks. The triangle inequality in $L^2$ gives
\[
\Big|\sqrt{\MSE}-|1-2p|\sqrt{\beta_{\mathrm{ext}}}\Big|\le\|T_1\|_2\le\sqrt{\frac{kr}{4n}},
\]
and squaring the upper half with $(a+b)^2\le2a^2+2b^2$ gives $\MSE\le kr/(2n)+2(1-2p)^2\beta_{\mathrm{ext}}$. Nothing about the algorithm beyond measurability was used. The identity $\E[e_j\mid S_{-i}]=L_{-i}$ holds for any hypothesis, because validation features are a.s.\ unseen and labels are independent of features. All of the excess error of blocked CV beyond the $O(\sqrt{kr/n})$ fold term is carried by $\beta_{\mathrm{ext}}$.
 
\emph{Lower bound.} Suppose $|1-2q_n|\ge\delta$ almost surely. Since $L=q_n+p(1-2q_n)$, any estimator $\hat T$ of $L$ computed from the data (and the algorithm and $\nu$, which do not depend on $p$) yields an estimator of $p$,
\[
T:=\frac{\hat T-q_n}{1-2q_n},\qquad (\hat T-L)^2=(1-2q_n)^2(T-p)^2\ge\delta^2(T-p)^2.
\]
The data are $N$ i.i.d.\ $\mathrm{Ber}(p)$ block labels together with features whose law does not depend on $p$. The two-point argument in the proof of \cref{lem:floor}, at $p_\pm=\tfrac12\pm\tfrac\varepsilon2$ with $\varepsilon=\tfrac1{4\sqrt N}$, therefore gives
\[
\max_\pm\E_\pm(T-p_\pm)^2\ge\frac{\varepsilon^2}8=\frac1{128N},\qquad\text{hence}\qquad \sup_p\E(\hat T-L)^2\ge\frac{\delta^2r}{128\,n}.
\]
The condition holds with $\delta=1$ for every algorithm with a constant extrapolant, including the block interpolator and the parity construction. For extrapolants with $q_n$ near $\tfrac12$ we make no claim. We do not claim the factor $k$ in the upper bound is necessary. Indeed, even the strongest coupling across folds that the model allows stays bounded away from perfect correlation, as the following observation shows.

\begin{remark}[Majority couples the folds most strongly at $k=2$]
\label{rem:extremal}
At $p=\tfrac12$ with constant extrapolants, each fold estimate is a signed deviation,
\[
\Lhat_i-\frac12=\big(\hat p_i-\tfrac12\big)\,s_i,
\]
where $\hat p_i$ is the average block label in fold $i$ and $s_i\in\{\pm1\}$ is a sign chosen measurably from $S_{-i}$. Under blocked folds the deviations $\hat p_i-\tfrac12$ are independent across folds, because the folds are disjoint unions of blocks. At $k=2$ the sign $s_1$ is a function of $\hat p_2$ and $s_2$ a function of $\hat p_1$, so the cross term factorizes:
\[
\E\big[(\hat p_1-\tfrac12)s_1(\hat p_2-\tfrac12)s_2\big]=\E\big[(\hat p_1-\tfrac12)s_2(\hat p_1)\big]\cdot\E\big[(\hat p_2-\tfrac12)s_1(\hat p_2)\big]\le\big(\E|\hat p_1-\tfrac12|\big)^2=\frac2\pi\Var(\hat p_1)(1+o(1)),
\]
with equality iff $s_2=\sgn(\hat p_1-\tfrac12)$ and $s_1=\sgn(\hat p_2-\tfrac12)$, which is majority. Thus among all algorithms with constant extrapolants, majority \emph{maximizes} the blocked-fold cross covariance at $k=2$, and its constant $\tfrac14(1+\tfrac2\pi)$ is the extremal value. Negating one of the two signs attains the minimum $\tfrac14(1-\tfrac2\pi)>0$ (negating both is a global sign flip and changes nothing), so no algorithm with constant extrapolants drives the blocked-fold MSE to zero or above majority's.
\end{remark}
 
\emph{Necessity of the stability term.} Let $n$ be even and $m=n/k$ odd (e.g.\ $k=2$, $m$ odd), and let $\cA$ interpolate and extrapolate the constant $\ind{|s|\text{ odd}}$ on a training set $s$. Every fold hypothesis has training size $n-m$ odd, hence extrapolates $1$, while the full-sample hypothesis extrapolates $0$. Then $q_{-i}\equiv1$, $q_n=0$, $\beta_{\mathrm{ext}}=1$, and $\Lhat_{\mathrm{CV}}=1-\hat p\to1-p$ while $L_n=p$, so $\MSE\to(1-2p)^2$, attaining $|1-2p|\sqrt{\beta_{\mathrm{ext}}}$, as the two-sided bound requires. The algorithm is a valid ERM (zero empirical risk) with a \emph{constant} extrapolant, so no capacity condition can exclude it. 
 
\subsection{Feature-partitioned folds}

\begin{proposition}[Folds that partition feature space need a condition on the class]
\label{prop:J2}
Under folds that partition feature space, there is an ERM (an ``interval construction'') for which $\MSE=(1-2p)^2$ while its stability term is $(1-2p)^2\beta_{\mathrm{ext}}=(1-2p)^2/k^2$. The bound of \cref{thm:J} therefore fails by a factor $k^2$, and adversaries that couple or balance the fold estimates also become possible. A sufficient repair is a no-cell-discrimination condition, requiring every extrapolant's average prediction on any held-out cell to match its global average to within $\delta$. Under it, blocked cross-validation is accurate up to an additional $2(1-2p)^2\delta^2$. This is a condition on the class, not on its capacity.
\end{proposition}

Now let features carry location. Take
\[
\nu=\mathrm{Unif}[0,1],\qquad I_i=\Big[\frac{i-1}{k},\frac ik\Big),\qquad i=1,\dots,k,
\]
so block $j$'s feature $U_j$ places it in space and the folds are feature intervals. Two things change at once. A fold's validation features are distributed as $\nu$ restricted to $I_i$ rather than as $\nu$, and the held-out region can be identified from where the training features lie.

The \emph{interval construction} uses the second change. It interpolates, and extrapolates
\[
u\;\longmapsto\;\ind{u\notin\mathcal I(s)},
\]
where $\mathcal I(s)$ is the largest cell that contains no training feature. For $s=S_{-i}$ this is $I_i$ up to negligible boundary effects, and for $s=S_n$ no cell is empty. Fold $i$'s validation predictions are therefore $0$ throughout $I_i$, while the full-sample extrapolant predicts $1$ off the (null) sample set:
\[
\Lhat_i=\hat p_i\to p,\qquad L_n=1-p,\qquad\text{so}\qquad \MSE\to(1-2p)^2 .
\]
Its extrapolation stability is nonetheless small, since $q_{-i}=1-\tfrac1k$ and $q_n=1$ give
\[
(1-2p)^2\beta_{\mathrm{ext}}=(1-2p)^2/k^2,
\]
so the conclusion of \cref{thm:J} fails by a factor $k^2$. The failure occurs in the $T_1$ term. Its conditional centering used $\E[e_j\mid S_{-i}]=L_{-i}$, which holds only when the validation features are distributed as $\nu$. 

\cref{rem:extremal} rules out coupling constructions in the i.i.d.-feature setting. In this model they become possible, since predictions on the identified held-out cell can depend on labels in the other cells. Both perfectly correlated and deterministically balanced fold estimates are then achievable.

A sufficient repair is \emph{no cell discrimination}. Suppose every possible extrapolant $h$ of the algorithm satisfies
\[
\big|\nu_{I}(h=1)-\nu(h=1)\big|\le\delta
\qquad\text{for every cell $I$ of the partition.}
\]
Then
\[
\E[e_j\mid S_{-i}]=p+(1-2p)\,\nu_{I_i}(\hat h_{-i}=1)\quad\text{differs from}\quad L_{-i}\quad\text{by at most}\quad |1-2p|\,\delta,
\]
and the proof of \cref{thm:J} goes through with an additional $2(1-2p)^2\delta^2$ term. This is a condition on the extrapolation \emph{class}, not on its VC dimension. The single function $\ind{u\notin I_1}$ has capacity one and maximal cell discrimination. 
 
\section{Simulation details}
\label{app:sim}

The field is a $40\times40$ grid. Two covariate fields $x_1,x_2$ and a residual field $z$ are independent stationary Gaussian random fields with Gaussian covariance and unit variance. Their correlation range, the distance at which the correlation falls to $0.05$, is about $6.9$ sites. Labels are $y=\ind{x_1-0.5x_2+z>0}$, so $p=\tfrac12$ marginally. Logistic regression uses $(x_1,x_2)$. The random forest ($60$ trees) and 1-NN use $(x_1,x_2)$ and the site coordinates, standardized for 1-NN. Cross-validation uses $k=4$ folds. Sites are grouped into $b\times b$ blocks, which are assigned to folds uniformly at random with balanced fold sizes, and $b=1$ is random CV. The target is the risk of the model fit on all sites, evaluated on a fresh independent field. It is computed from the conditional label probability $\Phi(x_1-0.5x_2)$ on $40{,}000$ draws of a uniform location and marginal covariates.

\begin{figure}[h]
\centering
\includegraphics[width=0.85\textwidth]{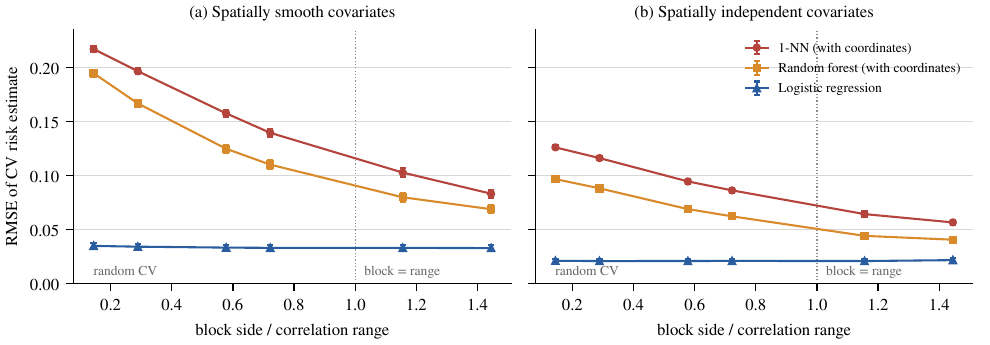}
\caption{RMSE of $k$-fold risk estimates against block side relative to the correlation range, with smooth (a) and spatially independent (b) covariates. Error bars are $\pm2$ standard errors over 300 replications.}
\label{fig:simboth}
\end{figure}

Panel (b) of \cref{fig:simboth} repeats the experiment with spatially independent covariates and the same smooth residual. The memorization effect is about half as large and has the same shape. With smooth covariates, logistic regression is slightly optimistic under random folds (bias $-0.017$, against $-0.008$ with independent covariates). This comes from chance correlation between covariates and residual within a single field, a leak outside the block model.

\section{Numerical verification}
\label{app:verify}

We checked the constants and asymptotic results of the paper numerically. Depending on the result, we used enumeration, finite-$n$ simulation, Gauss--Legendre quadrature of the Gaussian limit functionals, or independent Gaussian Monte Carlo. The code is in the supplement.

\begin{center}
\setlength{\tabcolsep}{4pt}
\begin{tabular}{lll}
\toprule
result & method & agreement\\
\midrule
\cref{thm:reduction}   & simulation, $2\!\times\!10^5$ trials & $<1.5\%$\\
\cref{lem:coupling}    & enumeration                    & $\le3\times10^{-16}$\\
\cref{thm:bias}        & simulation, $4\!\times\!10^5$ trials & $<3\%$\\
\cref{thm:mse}         & MC $+$ simulation $+$ mpmath & $12$ digits (series)\\
\cref{cor:identity}    & closed form, $r\to\infty$            & $5$ digits\\
\cref{thm:phi2}        & closed form vs.\ MC; Brent           & $9$ digits ($\mu^*$)\\
\cref{tab:Cstar}       & quadrature $+$ Brent                 & $10$ digits\\
\cref{thm:reversal}    & quadrature, $\sup_\mu\Fr(r,k,\mu)$   & $10$ digits\\
\cref{thm:dichotomy}   & simulation of $\Amem$                & $<1\%$\\
\cref{thm:randcollapse}& MC, uniform in $\mu$                 & $O(1/r)$ as claimed\\
\cref{rem:extremal}    & MC                                    & $4$ digits\\
\cref{app:mse}         & sympy                        & exact ($0$)\\
\bottomrule
\end{tabular}
\end{center}

\section{Notations}
\label{sec:notation}

\begin{table}[h]
\centering
\begin{tabular}{cl}
\toprule
Symbol & Meaning\\
\midrule
$n$ & number of sites\\
$r$ & block size (sites per block); $r\mid n$\\
$N:=n/r$ & number of blocks (effective sample size)\\
$k$ & number of folds; $k\mid n$\\
$m:=n/k$ & fold size\\
$s\in\{1,\dots,n\}$ & a site\\
$j\in\{1,\dots,N\}$ & a block index\\
$i\in\{1,\dots,k\}$ & a fold index\\
\bottomrule
\end{tabular}
\caption{Field structure and dimensions}
\end{table}

\begin{table}[h]
\centering
\begin{tabular}{cl}
\toprule
Symbol & Meaning\\
\midrule
$B_j$ & block label, i.i.d.\ $\mathrm{Ber}(p)$\\
$y_s=B_j$ & site label (shared within block $j$)\\
$p$ & block-label success probability\\
$q:=1-p$ & complementary probability\\
$U_j\sim\nu$ & block feature, atomless law $\nu$ (from \cref{sec:dichotomy})\\
$S_n=(y_1,\dots,y_n)$ & labeled sample\\
$S=\sum_j B_j\sim\mathrm{Bin}(N,p)$ & number of $1$-labeled blocks\\
$\hat p:=\tfrac1n\sum_s y_s$ & empirical label mean\\
\bottomrule
\end{tabular}
\caption{Labels, features, and distribution}
\end{table}

\begin{table}[h]
\centering
\begin{tabular}{cl}
\toprule
Symbol & Meaning\\
\midrule
$\cA$ & a generic (permutation-invariant) ERM\\
$\Amaj$ & majority algorithm (cannot memorize)\\
$\Amem$ & block interpolator (memorizes seen blocks)\\
$h_0,h_1$ & constant predictors ($L(h_0)=p$, $L(h_1)=1-p$)\\
$L(h):=\E_{(U,B)}[\ind{h(U)\neq B}]$ & population risk of $h$\\
$q_h:=\Prob_{U\sim\nu}(h(U)=1)$ & probability that $h$ predicts $1$ on a fresh feature\\
$H:=\ind{\sum_s y_s>n/2}$ & full-sample majority indicator\\
\bottomrule
\end{tabular}
\caption{Algorithms and hypotheses}
\end{table}

\begin{table}[h]
\centering
\begin{tabular}{cl}
\toprule
Symbol & Meaning\\
\midrule
$I_1,\dots,I_k$ & folds (partition of sites, size $m$ each)\\
blocked folds & contiguous folds aligned with blocks ($r\mid m$)\\
random folds & uniform partition, independent of field\\
$X_i:=\sum_{s\in I_i}y_s$ & fold-$i$ label count\\
$Y_{-i}:=\sum_{s\notin I_i}y_s$ & training label count for fold $i$\\
$\theta:=(n-m)/2$ & majority threshold on training set\\
$A_i$ & number of $1$-labeled blocks in fold $i$ (blocked)\\
$C_j$ & \# fold-$1$ sites in block $j$ (hypergeometric)\\
$w_j:=r-C_j$ & block $j$'s contribution to fold-$1$ training\\
$Y_{-j}:=\sum_{\ell\neq j}w_\ell B_\ell$ & training sum with block $j$ removed\\
\bottomrule
\end{tabular}
\caption{Fold geometry and fold-level counts}
\end{table}

\begin{table}[h]
\centering
\begin{tabular}{cl}
\toprule
Symbol & Meaning\\
\midrule
$\Lhat_i$ & fold-$i$ average $0$--$1$ loss of $\cA(S_{-i})$\\
$\Lhat_{\mathrm{CV}}:=\tfrac1k\sum_i\Lhat_i$ & $k$-fold CV estimator\\
$\MSE:=\E[(\Lhat_{\mathrm{CV}}-L(\cA(S_n)))^2]$ & mean-squared error criterion\\
$\MSE^{(k)}_{\mathrm{blocked}}$ & blocked-fold MSE\\
$\MSE^{(k)}_{\mathrm{rand}}$ & random-fold MSE\\
$\beta_{\mathrm{ext}}:=\E[(\bar q_{-\cdot}-q_n)^2]$ & extrapolation stability\\
$q_n$ & $q_h$ for the full-sample hypothesis\\
$\bar q_{-\cdot}$ & average of $q_h$ over the fold hypotheses\\
\bottomrule
\end{tabular}
\caption{Estimator and accuracy criterion}
\end{table}

\begin{table}[h]
\centering
\begin{tabular}{cl}
\toprule
Symbol & Meaning\\
\midrule
$Z\sim N(0,1)$ & standardized field fluctuation of $\hat p-p$\\
$\tilde Z\sim N(\mu,1)$ & tilted field fluctuation (critical regime)\\
$\mu$ & standardized signal, $p=\tfrac12+\mu\sigma_G$\\
$\sigma_G=\sqrt{pqr/n}$ & field fluctuation scale\\
$V_1,\dots,V_k$ & fold-sampling fluctuations of $X_i-m\hat p$\\
 & (exchangeable, $\sum_i V_i=0$, corr.\ $-1/(k-1)$)\\
$\lambda:=1-1/k$ & fraction of sites in each training set\\
$t:=k-1$ & shorthand\\
$c:=\sqrt{(k-1)r}$ & threshold in the fold majority event ($\{Y_{-i}>\theta\}=\{V_i<cZ\}$)\\
$\varphi,\Phi$ & standard normal density, distribution\\
\bottomrule
\end{tabular}
\caption{Gaussian limit objects and standardizations}
\end{table}

\begin{table}[h]
\centering
\begin{tabular}{cl}
\toprule
Symbol & Meaning\\
\midrule
$\Fr(r,k)$ & limit of $n\cdot\MSE^{(k)}_{\mathrm{rand}}$ at $p=\tfrac12$\\
$\Fr(r,k,\mu)$ & tilted random-fold limit\\
$\Phic(k,\mu)$ & blocked-fold limit (factor $r$ pulled out)\\
$E_4(r,k)$ & arcsine cross-term in $\Fr$\\
$C^*(k):=\sup_\mu\Phic(k,\mu)$ & blocked-fold minimax constant\\
$\mu^*(k)$ & maximizing tilt\\
$4C^*(k)$ & large-$r$ ratio of worst-case MSEs, blocked to random ($\ge2$)\\
\bottomrule
\end{tabular}
\caption{Limit functionals and minimax constants}
\end{table}

\begin{table}[h]
\centering
\begin{tabular}{cl}
\toprule
Symbol & Meaning\\
\midrule
$\eta_i:=\sqrt r Z+\sqrt t V_i$ & multiplier of $I_i$ in \eqref{eq:Frep}\\
$\xi_i:=V_i-cZ$ & sign variable of fold $i$ ($I_i=-\tfrac12\sgn\xi_i$)\\
$I_i:=\ind{V_i<cZ}-\tfrac12$ & centered fold indicator\\
$s^2:=1+c^2=1+tr$ & variance of $\xi_i$\\
$\rho=\tfrac{t^2r-1}{t\,s^2}$ & standardized correlation of $(\xi_1,\xi_2)$\\
$\alpha=\tfrac{\sqrt t(1-r)}{s}$ & regression coefficient $\E[\eta_1\hat x]$\\
$\beta=-\tfrac{s}{\sqrt t}$ & regression coefficient $\E[\eta_1\hat y]$\\
$P,Q$ & conditional-mean coefficients\\
$C$ & conditional covariance $\Cov(\eta_1,\eta_2\mid\hat x,\hat y)$\\
\bottomrule
\end{tabular}
\caption{Cross-term regression data (proof of \cref{thm:mse})}
\end{table}

\begin{table}[h]
\centering
\begin{tabular}{cl}
\toprule
Symbol & Meaning\\
\midrule
$d(y):=\mathrm{dist}(y,\pi\mathbb Z)$ & distance to $\pi\mathbb Z$\\
$m_a:=\#\{\ell:w_\ell=a\}$ & weight multiplicities\\
$M$ & number of nonzero weights\\
$\sigma^2:=\tfrac14\sum_\ell w_\ell^2$ & variance of weighted sum\\
$\mu_Y:=\tfrac12\sum_\ell w_\ell$ & mean of weighted sum\\
$\phi_c(\theta)=\prod_\ell\cos(w_\ell\theta/2)$ & centered characteristic function\\
$\Sigma_4:=\sum_\ell w_\ell^4$ & fourth-moment sum\\
$\varepsilon$ & adjacent-mass constant\\
$\mathcal G$ & good event in bias proof\\
\bottomrule
\end{tabular}
\caption{Local limit theorem apparatus (\cref{app:bias})}
\end{table}

\end{document}